\documentclass[journal]{IEEEtran}
\usepackage{amsmath,amssymb,amsthm,graphicx,cite,booktabs,multirow,algorithm,algpseudocode}
\usepackage[T1]{fontenc}
\usepackage{xcolor}
\usepackage{array}
\usepackage{url}
\usepackage{tikz}
\usetikzlibrary{arrows.meta,positioning,shapes.geometric,shapes.symbols,calc,fit,backgrounds}
\definecolor{eaaDark}{HTML}{4A148C}
\definecolor{eaaMid}{HTML}{7B1FA2}
\definecolor{eaaLight}{HTML}{F3E5F5}
\definecolor{oiBlue}{HTML}{4A148C}
\definecolor{oiOrange}{HTML}{7B1FA2}
\definecolor{oiGreen}{HTML}{6A1B9A}
\definecolor{oiVerm}{HTML}{4A148C}
\definecolor{oiPurple}{HTML}{7B1FA2}
\definecolor{oiGold}{HTML}{8E24AA}
\definecolor{oiInk}{HTML}{4A148C}
\definecolor{oiGray}{HTML}{6A1B9A}
\tikzset{
  eaa box/.style={draw=eaaDark, line width=1.05pt, rounded corners=2pt, fill=#1!8, fill=eaaLight,
    inner sep=0pt, anchor=south west},
  eaa title/.style={font=\footnotesize, text=#1, text=eaaDark, inner sep=0pt, anchor=north west},
  eaa txt/.style={font=\scriptsize, text=eaaDark, inner sep=0pt, align=left},
  eaa small/.style={eaa txt, font=\fontsize{6.5}{7.6}\selectfont},
  eaa note/.style={font=\fontsize{6}{7}\selectfont, text=eaaDark!70, inner sep=0.4pt},
  eaa arrow/.style={-{Stealth[length=2.6mm,width=2.0mm]}, line width=1.35pt, draw=#1, rounded corners=2pt},
  eaa arrow/.default=eaaDark,
  eaa tile/.style={inner sep=0pt, draw=eaaDark!35, line width=0.45pt},
  eaa tag/.style={font=\fontsize{6.5}{7}\selectfont, text=eaaDark, fill=white, fill opacity=0.88, text opacity=1,
    inner xsep=1.5pt, inner ysep=0.5pt, rounded corners=1pt, anchor=south},
  eaa layer/.style={draw=eaaDark, line width=0.9pt, rounded corners=1.5pt, fill=eaaMid!22,
    minimum width=0.52cm, minimum height=1.45cm, inner sep=0.8pt, font=\scriptsize, align=center, text=eaaDark},
  eaa servo/.pic={
    \draw[eaaDark!25, line width=0.35pt] (0,0) -- (0.7,0) (0.35,-0.14) -- (0.35,0.14);
    \draw[eaaDark, line width=1.0pt, line cap=round, line join=round]
      (0,-0.11) -- (0.2,-0.11) -- (0.48,0.11) -- (0.7,0.11);
  },
  eaa pulse/.pic={
    \draw[eaaDark!25, line width=0.35pt] (0,0) -- (0.72,0);
    \foreach \k in {0,1,2}{
      \draw[eaaDark, line width=1.0pt, line cap=round, line join=round, xshift=\k*0.24cm]
        (0,0) -- (0.02,0.26) .. controls (0.06,0.06) and (0.12,0.01) .. (0.24,0);
    }
  },
  eaa band/.pic={
    \fill[eaaMid!20] (0,-0.09) rectangle (0.72,0.09);
    \draw[eaaMid, line width=0.5pt] (0,-0.09) -- (0.72,-0.09) (0,0.09) -- (0.72,0.09);
    \draw[eaaDark!40, line width=0.4pt, dash pattern=on 1pt off 1pt, domain=0:0.72, samples=40]
      plot (\x,{0.18*sin(\x*700)});
    \draw[eaaDark, line width=0.8pt, line join=round, domain=0:0.72, samples=60]
      plot (\x,{max(-0.09,min(0.09,0.18*sin(\x*700)))});
  },
  eaa coach/.pic={
    \fill[eaaMid!30, domain=0.4:0.9, samples=28]
      (0.4,0) -- plot (\x,{0.05+2.1*(\x/1.3)*(1-\x/1.3)}) -- (0.9,0) -- cycle;
    \draw[eaaDark!35, line width=0.35pt] (0,0) -- (1.3,0);
    \draw[eaaDark, line width=1.0pt, domain=0:1.3, samples=40]
      plot (\x,{0.05+2.1*(\x/1.3)*(1-\x/1.3)});
    \node[eaa note, below] at (0.65,0) {$\hat c$};
  },
  eaa bound/.pic={
    \draw[eaaDark!30, line width=0.35pt] (0,0) -- (1.15,0);
    \fill[eaaMid] (0,-0.05) rectangle (0.95,0.05);
    \draw[eaaDark, line width=0.9pt] (0.82,-0.13) -- (0.82,0.13);
    \node[eaa note, right] at (1.15,0) {$\sigma_i$};
  },
  eaa ok/.pic={
    \fill[eaaDark] (0,0) circle (0.08);
    \draw[white, line width=0.55pt, line cap=round, line join=round]
      (-0.04,0.0) -- (-0.01,-0.03) -- (0.045,0.035);
  },
  eaa block/.pic={
    \draw[eaaDark, line width=0.7pt, rounded corners=1pt, fill=eaaLight, pic actions]
      (0,-0.18) rectangle (0.38,0.18);
    \foreach \i in {0,...,3}{\fill[eaaMid] (0.06+\i*0.075,-0.11) rectangle ++(0.035,0.22);}
    \draw[eaaDark, line width=0.7pt, -{Stealth[length=1.1mm,width=1.0mm]}]
      (-0.05,0) .. controls (-0.02,0.36) and (0.4,0.36) .. (0.44,0.06);
  },
}
\newtheorem{proposition}{Proposition}
\newtheorem{corollary}{Corollary}
\tikzset{
  blk/.style={draw=eaaDark, line width=0.9pt, rounded corners=2pt, fill=eaaLight, align=center,
    font=\scriptsize, text=eaaDark, inner sep=2.5pt},
  grp/.style={draw=eaaDark!60, line width=0.6pt, rounded corners=3pt, dash pattern=on 2pt off 1.2pt,
    inner sep=4pt},
  grptitle/.style={font=\scriptsize\bfseries, text=eaaDark, anchor=south west, inner sep=1pt},
  arr/.style={-{Stealth[length=2.0mm,width=1.6mm]}, line width=0.9pt, draw=eaaDark, rounded corners=2pt},
  lbl/.style={font=\fontsize{6.5}{7.5}\selectfont, text=eaaDark, inner sep=1pt},
}
\newcommand{\navFFoldSucc}{17}
\newcommand{\navFFoldCI}{[11, 26]}
\newcommand{\navFFoldArr}{37}
\newcommand{\navFFoldTime}{57}
\newcommand{\navFFoldFall}{5}
\newcommand{\navFFoldColl}{3}
\newcommand{\navFFoldStuck}{62}
\newcommand{\navFFoldSlow}{13}

\newcommand{\navFFoldMaze}{85}

\newcommand{\navFFnavSucc}{91}
\newcommand{\navFFnavCI}{[84, 95]}
\newcommand{\navFFnavArr}{97}
\newcommand{\navFFnavTime}{69}
\newcommand{\navFFnavFall}{0}
\newcommand{\navFFnavColl}{3}
\newcommand{\navFFnavStuck}{0}
\newcommand{\navFFnavSlow}{6}
\newcommand{\navFFnavN}{100}

\newcommand{\navFFtuneSucc}{93}
\newcommand{\navFFtuneCI}{[86, 97]}
\newcommand{\navFFtuneArr}{98}
\newcommand{\navFFtuneTime}{61}
\newcommand{\navFFtuneFall}{0}
\newcommand{\navFFtuneColl}{4}
\newcommand{\navFFtuneStuck}{1}
\newcommand{\navFFtuneSlow}{2}

\newcommand{\navFSoldSucc}{5}
\newcommand{\navFSoldCI}{[2, 11]}
\newcommand{\navFSoldArr}{22}
\newcommand{\navFSoldTime}{64}
\newcommand{\navFSoldFall}{4}
\newcommand{\navFSoldColl}{15}
\newcommand{\navFSoldStuck}{66}
\newcommand{\navFSoldSlow}{10}

\newcommand{\navFSnavSucc}{74}
\newcommand{\navFSnavCI}{[65, 82]}
\newcommand{\navFSnavArr}{91}
\newcommand{\navFSnavTime}{64}
\newcommand{\navFSnavFall}{1}
\newcommand{\navFSnavColl}{7}
\newcommand{\navFSnavStuck}{8}
\newcommand{\navFSnavSlow}{10}

\newcommand{\navFSnavMaze}{60}

\newcommand{\navFStuneSucc}{79}
\newcommand{\navFStuneCI}{[70, 86]}
\newcommand{\navFStuneArr}{87}
\newcommand{\navFStuneTime}{60}
\newcommand{\navFStuneFall}{3}
\newcommand{\navFStuneColl}{12}
\newcommand{\navFStuneStuck}{4}
\newcommand{\navFStuneSlow}{2}

\newcommand{\navFStuneMaze}{35}

\newcommand{\navZeroSucc}{0}
\newcommand{\navZeroCI}{[0, 4]}
\newcommand{\navZeroArr}{23}
\newcommand{\navZeroTime}{--}
\newcommand{\navZeroFall}{60}
\newcommand{\navZeroColl}{40}
\newcommand{\navZeroStuck}{0}
\newcommand{\navZeroSlow}{0}

\newcommand{\navFFnocbfSucc}{88}
\newcommand{\navFFnocbfCI}{[80, 93]}
\newcommand{\navFFnocbfArr}{96}
\newcommand{\navFFnocbfTime}{67}
\newcommand{\navFFnocbfFall}{0}
\newcommand{\navFFnocbfColl}{7}
\newcommand{\navFFnocbfStuck}{0}
\newcommand{\navFFnocbfSlow}{5}

\begin{document}
\title{From a Rider's Manual to Riding Like a Pro: Skill-Retaining Reinforcement Learning for a Humanoid on a Self-Balancing Wheel}

\author{Aliasghar~Arab and Farshad~Khorrami%
\thanks{A. Arab is with the Department of Mechanical and Aerospace Engineering, New York University, and the Grove School of Engineering, The City College of New York.
F. Khorrami is with the Department of Electrical and Computer Engineering, New York University.
(email: aliasghar.arab@nyu.edu).
Project page with videos and interactive demonstrations: \protect\url{https://aliarb.github.io/humanoid-ride/}.}}
\maketitle

\begin{abstract}
Can a humanoid learn to ride a self-balancing wheel the way a person does: from a few vague rules in a manual, through supervised practice, to riding like a pro? The rider never commands the wheel; it leans to move and twists its hips to turn. We write the manual as goal and failure predicates, a safe set, and sign rules, and pose each new skill as a constrained problem: improve it while every earlier skill keeps its certificate. Earned-Authority Apprenticeship gives a residual policy more authority over a manual-based prior one tier at a time and keeps a checkpoint only when fresh episodes certify the earlier skills; we prove that kept checkpoints retain them with probability at least \(1-\delta\). In MuJoCo, practice turns a prior that completes no turn into a rider with at least 87\% turn and 90\% polygon success, a navigation layer added without retraining raises held-out maze and park success from \navFFoldSucc\% to \navFFnavSucc\%, and with an earned posture schedule the rider keeps a quarter of the pro crouch, finishing 9 of 10 polygons without a fall, but does not hold half of it. The retention filter has not yet been run, and all results are single-seed simulation. Videos and interactive demonstrations are at \url{https://aliarb.github.io/humanoid-ride/}.
\end{abstract}


\section{Introduction}
\begin{figure}[!t]
\centering
\begin{tikzpicture}[x=1cm, y=1cm, font=\scriptsize, line cap=round, line join=round,
  limb/.style={draw=eaaDark, line width=4.6pt},
  limbin/.style={draw=white, line width=3.0pt},
  tiny/.style={font=\fontsize{5.5}{6.2}\selectfont, text=eaaDark, inner sep=0.5pt}]
\useasboundingbox (0,0) rectangle (8.75,4.72);
\node[inner sep=0pt, anchor=south] (hum) at (0.95,0.42) {\includegraphics[height=2.85cm]{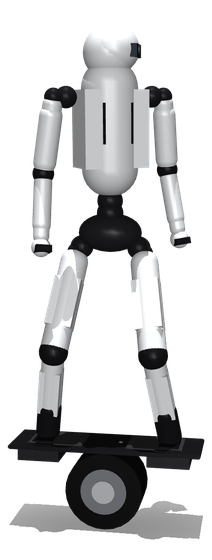}};
\begin{scope}[shift={(0.95,1.86)}]
  \draw[eaaDark, line width=0.65pt, fill=eaaMid] (-0.49,-0.02) -- (0,-0.1) -- (0.49,-0.02) -- (0.49,0.3) -- (0,0.24) -- (-0.49,0.3) -- cycle;
  \draw[eaaDark, line width=0.45pt, fill=white] (-0.45,0.02) -- (-0.01,-0.05) -- (-0.01,0.25) -- (-0.45,0.31) -- cycle;
  \draw[eaaDark, line width=0.45pt, fill=white] (0.45,0.02) -- (0.01,-0.05) -- (0.01,0.25) -- (0.45,0.31) -- cycle;
  \draw[eaaDark, line width=0.4pt] (-0.37,0.08) -- (-0.11,0.045);
  \draw[eaaDark, line width=0.4pt, fill=white] (-0.24,0.06) circle (0.045);
  \draw[eaaDark, line width=0.4pt] (-0.25,0.12) -- (-0.22,0.24);
  \foreach \t in {0,1,2,3}{\draw[eaaDark!55, line width=0.35pt] (0.08,{0.03+\t*0.058}) -- (0.38,{0.065+\t*0.058});}
\end{scope}
\foreach \p/\r in {{(1.28,3.25)}/0.03, {(1.4,3.38)}/0.045, {(1.55,3.52)}/0.06}{
  \draw[eaaDark, line width=0.45pt, fill=white] \p circle (\r);}
\node[cloud, cloud puffs=13, cloud puff arc=115, aspect=1.6, draw=eaaDark, line width=0.6pt,
      fill=white, minimum width=2.15cm, minimum height=1.34cm, inner sep=0pt] at (2.18,4.0) {};
\node[inner sep=0pt] at (2.18,4.12) {\includegraphics[height=0.66cm]{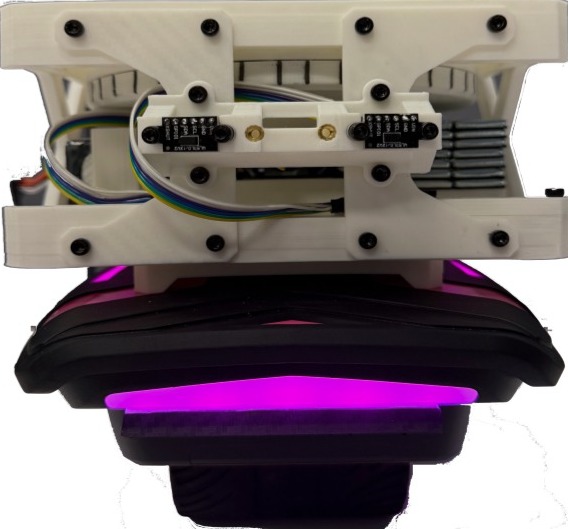}};
\node[tiny] at (2.18,3.62) {lean?\quad twist?};
\node[font=\fontsize{6.5}{7.5}\selectfont, text=eaaDark] at (1.15,0.2) {(a) read the manual};
\node[inner sep=0pt, draw=eaaDark, line width=0.5pt, anchor=north east] (hw) at (8.75,4.72)
  {\includegraphics[height=0.8cm]{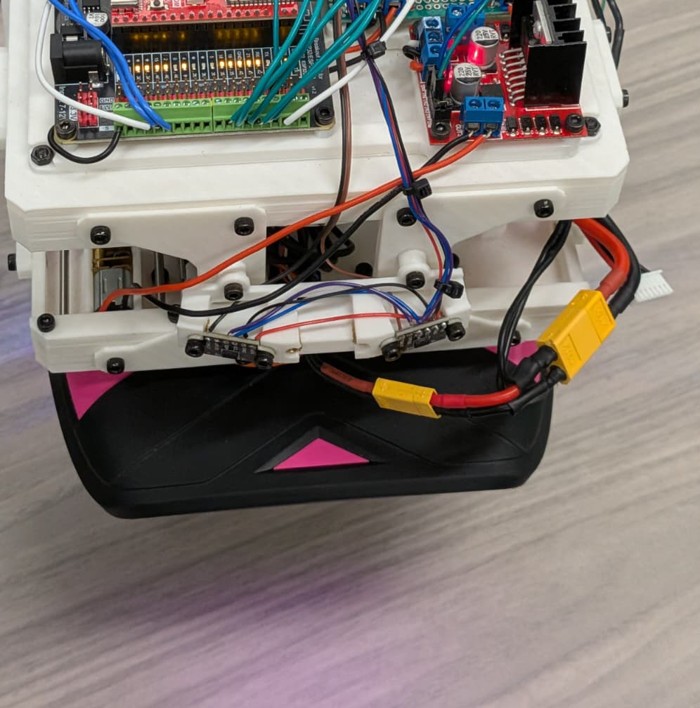}};
\node[tiny, fill=white, fill opacity=0.85, text opacity=1, anchor=south] at (hw.south) {X-Wheel};
\node[inner sep=0pt, draw=eaaDark, line width=0.5pt, anchor=south east] (pro) at (8.75,0.3)
  {\includegraphics[height=1.22cm, trim=10 30 10 55, clip]{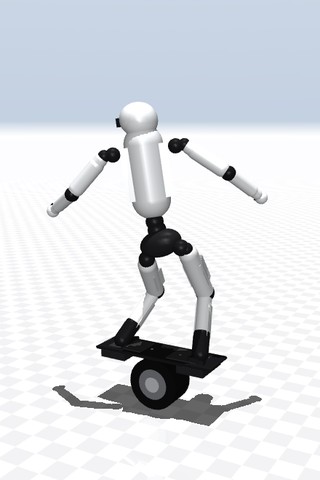}};
\node[tiny, fill=white, fill opacity=0.85, text opacity=1, anchor=north] at (pro.north) {goal: pro};
\def\X{3.3}\def\W{4.05}
\node[eaa box=eaaDark, minimum width=\W cm, minimum height=1.64cm] (pr) at (\X,3.02) {};
\node[eaa title=eaaDark, font=\scriptsize] at (\X+0.09,4.58) {Prior $a_0(z)$: the manual};
\node[eaa small, anchor=north west] at (\X+0.09,4.28)
  {\textbf{Do:} lean forward to go, back to brake;\\[0.2pt]
   \hspace*{0.5em}twist the hips to turn; brake early\\[1.2pt]
   \textbf{Don't} (safety): lean past the band;\\[0.2pt]
   \hspace*{0.5em}tip past the pitch and roll limits};
\node[eaa box=eaaDark, minimum width=\W cm, minimum height=2.12cm] (rp) at (\X,0.62) {};
\node[eaa title=eaaDark, font=\scriptsize] at (\X+0.09,2.65) {Residual $\pi_\theta(u\mid z,c)$, $D_k$ blocks};
\begin{scope}[shift={(\X+0.1,2.0)}]
  \node[tiny, anchor=west] at (0,0) {$z,c$};
  \draw[eaaDark, line width=0.6pt, -{Stealth[length=1.1mm,width=1.0mm]}] (0.4,0) -- (0.56,0);
  \pic at (0.64,0) {eaa block};
  \pic at (1.24,0) {eaa block};
  \pic[dash pattern=on 1.2pt off 0.8pt] at (1.84,0) {eaa block};
  \draw[eaaDark, line width=0.6pt, -{Stealth[length=1.1mm,width=1.0mm]}] (2.3,0) -- (2.48,0);
  \node[tiny, anchor=west] at (2.5,0) {$u$};
  \node[tiny, anchor=north, text=eaaDark!85] at (2.03,-0.21) {new: $F{\equiv}0$};
  \node[tiny, anchor=west, align=left, text=eaaDark!85] at (2.82,-0.1) {promotion\\inserts\\identity\\blocks};
\end{scope}
\draw[eaaDark!35, line width=0.4pt] (\X+0.1,1.42) -- (\X+\W-0.1,1.42);
\node[tiny, anchor=north west] at (\X+0.09,1.37) {one block};
\begin{scope}[shift={(\X+0.3,1.03)}]
  \draw[eaaDark, line width=0.5pt, -{Stealth[length=0.9mm,width=0.9mm]}] (0,0) -- (0.3,0);
  \tikzset{lyr/.style={draw=eaaDark, line width=0.5pt, rounded corners=1pt, fill=eaaMid!22, inner xsep=1.2pt,
          inner ysep=0pt, minimum height=0.27cm, font=\fontsize{5.5}{6}\selectfont, text=eaaDark, anchor=west}}
  \node[lyr] (b0) at (0.3,0) {Dense};
  \node[lyr, right=1.2pt of b0] (b1) {LayerNorm};
  \node[lyr, right=1.2pt of b1] (b2) {Swish};
  \node[tiny, anchor=west] (x4) at ([xshift=0.5pt]b2.east) {$\times4$};
  \node[draw=eaaDark, circle, line width=0.5pt, fill=white, inner sep=0pt, minimum size=0.21cm,
        font=\fontsize{6}{6}\selectfont] (pp) at (3.25,0) {$+$};
  \draw[eaaDark, line width=0.5pt, -{Stealth[length=0.9mm,width=0.9mm]}] (x4.east) -- (pp.west);
  \draw[eaaDark, line width=0.5pt, -{Stealth[length=0.9mm,width=0.9mm]}, rounded corners=1.5pt]
    (0.12,0) -- (0.12,-0.25) -| (pp.south);
  \node[tiny, fill=eaaLight, text=eaaDark!85] at (1.7,-0.25) {skip: $h\mapsto h+F(h)$};
  \draw[eaaDark, line width=0.5pt, -{Stealth[length=0.9mm,width=0.9mm]}] (pp.east) -- ++(0.15,0);
\end{scope}
\node[draw=eaaDark, circle, line width=0.9pt, fill=eaaLight, inner sep=0pt, minimum size=0.36cm, font=\small] (bl)
  at (\X+\W+0.62,2.45) {$+$};
\draw[eaa arrow] (\X+\W,3.66) -| (bl.north);
\node[tiny, anchor=south west] at (\X+\W+0.03,3.72) {$s_k a_0$};
\draw[eaa arrow] (\X+\W,2.0) -| (bl.south);
\node[tiny, anchor=north west] at (\X+\W+0.0,1.94) {$g_k\Delta(u)$};
\draw[eaa arrow] (bl.east) -- ++(0.42,0);
\node[tiny, anchor=south] at (\X+\W+0.98,2.52) {$a$};
\draw[eaa arrow, line width=0.9pt, dash pattern=on 2pt off 1.3pt] (1.48,2.02) .. controls (2.4,2.1) and (2.6,3.3) .. (\X-0.02,3.3);
\node[tiny, rotate=0, fill=white, align=center] at (2.55,2.6) {hand-\\coded};
\node[font=\fontsize{6.5}{7.5}\selectfont, text=eaaDark] at (\X+\W/2+0.3,0.2) {(b) practice with a network that grows in depth};
\end{tikzpicture}
\caption{From a manual to a depth-growing skill. (a) Like a person starting on a one-wheel, the humanoid, shown as our MuJoCo model, begins from a rider's manual: what to do (lean to go and brake, twist the hips to turn, brake early) and, for safety, what not to do (lean past the band, tip over). The thought bubble and the top-right tile show the X-Wheel hardware, a self-balancing one-wheel platform~\cite{harwani2026event}; the bottom-right tile is the simulated rider in the pro posture targeted in Sec.~\ref{sec:exp}. The rider was trained in simulation only. Reading is schematic; we translate the rules into a physics prior $a_0$ by hand and do not parse text. (b) A residual policy practices on top of the prior. The blend gives the prior weight $s_k$ and the residual authority $g_k$. Each of the $D_k$ residual blocks applies Dense, LayerNorm, Swish four times and adds a skip, so the depth is $4D_k$. Every promotion inserts identity-initialized blocks (dashed), so the network grows without changing the current policy. Depth growth is specified but not evaluated in this paper; all reported runs use a fixed two-layer network.}
\label{fig:teaser}
\end{figure}

\IEEEPARstart{A}{person} learning to ride a one-wheel usually starts with a short manual: lean forward to go, lean back to slow down, twist the hips to turn, and brake earlier than feels natural because the board answers late. It also lists what not to do, for safety: do not lean past your stance, do not ride faster than you can stop, do not tip over. The rules give the right sign of each action but say little about timing, friction, or recovery. Those are learned through supervised practice, and the rider is trusted with harder maneuvers only after showing the easier ones. We ask whether a humanoid can learn to ride a balancing wheel the same way: start from the manual, practice under a supervisor whose help fades, and earn harder skills only once the easier ones are safe. The end point is the arc a person goes through: from a first wobbly stand, to turns and stops, to getting anywhere through a crowded park, to riding like a pro, low, with knees bent and arms out (Fig.~\ref{fig:teaser}).

Humanoids trained with reinforcement learning (RL) now stand, walk, and recover from pushes~\cite{xie2018cassie,li2021cassie,siekmann2021gaits,radosavovic2024humanoid}. Riding a vehicle is a different problem. We study a humanoid on a self-balancing wheel whose hub loop it never commands (Fig.~\ref{fig:system}). Both soles are fixed to the deck, so the rider is a balancer stacked on a balancer. Leaning shifts the center of mass, and the hub turns that into speed about half a second later. A hip twist yaws the wheel only when the twist exceeds tire breakaway~\cite{harwani2026event}. A residual policy that treats the deck as fixed ground spends its samples on commands the tire ignores~\cite{johannink2019residual,silver2018residual}.

Two questions follow from the manual. The first is what the manual actually specifies. It names goals and forbidden outcomes, and it fixes the sign of a few cause--effect relations, but it names no reward, gain, or timing law. The second is what it means to earn a harder skill. A curriculum that trains skills in order~\cite{bengio2009curriculum,narvekar2020curriculum} can forget earlier ones while it learns the next~\cite{kirkpatrick2017overcoming}. Replay of old tasks~\cite{rolnick2019experience} makes forgetting less likely but does not rule it out, and a test on the episodes used to pick a checkpoint is not evidence that the skill is still there. We therefore pose each new tier as a constrained problem and give a learner whose kept policies provably stay inside the constraint, with high probability and in simulation.

Riding a turn is also not the same as getting somewhere, and riding well is not the same as riding like a rider. When we pointed a trained rider straight at the waypoints of park scenes, it rarely finished. Most runs ended stuck against a bench or a tree, not in a fall, so we add a navigation layer designed around the rider's limits. Experienced riders carry a deep crouch, knees bent and arms out; posture is a natural first authority to hand over one level at a time.

Our contributions are the following.
\begin{enumerate}
\item \emph{A formulation of learning from vague instructions.} Skill instructions become goal and failure predicates, safety rules a safe set, the rules on what to do sign constraints that a prior can satisfy without fixing gains, and the skill order a tier map. Learning a tier is a constrained problem over the set of policies that keep every earlier certificate.
\item \emph{Earned-Authority Apprenticeship with retained skills.} A shield keeps the lean inside the safe set for every residual and authority. Identity-initialized growth makes the first policy of a tier feasible. An acceptance filter keeps a checkpoint only after fresh-episode Clopper--Pearson bounds place it in the constraint set, and we prove that every accepted checkpoint is feasible with probability at least \(1-\delta\). A trust-region bound on return loss is given for comparison.
\item \emph{A learning process} that instantiates the method: a frontier coach with tier replay, a schedule for authority, prior weight, and depth, a reward, an observer, and an earned posture authority.
\item \emph{Experiments and validation} in simulation: the fixed-authority special case turns where the prior alone does not and holds across a friction sweep; a navigation layer added without retraining raises held-out success from \navFFoldSucc\% to \navFFnavSucc\% (forward stance) and from \navFSoldSucc\% to \navFSnavSucc\% (sideways stance); and a first, preliminary test of earned posture authority: a forced schedule that fails, with its diagnosis, and an earned schedule that keeps a quarter of the pro crouch.
\end{enumerate}

\subsection{Related work}
Model-based walking uses preview control of the zero-moment point~\cite{kajita2003preview}. Policy gradients learned balance on simple bipeds~\cite{tedrake2004biped,morimoto2004biped}, and a residual can enlarge the region of a model-based balance controller~\cite{kumar2018balance}. On Cassie and Digit, learned policies track speed and heading and cross disturbances~\cite{xie2018cassie,li2021cassie,rodriguez2021deepwalk,siekmann2021gaits,castillo2021digit}. Push recovery has transferred to an exoskeleton~\cite{duburcq2022atalante}, a spring-mass model has guided a learned gait~\cite{green2021spring}, and a full humanoid has walked outdoors~\cite{radosavovic2024humanoid}. These systems balance one body. Single-wheel and ball-balancing robots balance with their own wheels~\cite{lauwers2006unicycle,nagarajan2014ballbot}, Cassie has ridden a Segway under model-based feedback~\cite{gong2019segway}, and a character has learned bicycle stunts with a given maneuver~\cite{tan2014bicycle}. Closest to our setting, humanoids have learned to ride a skateboard: in simulation on REEM-C with massively parallel RL~\cite{thibault2024skateboarding}, and on a Unitree G1 in hardware with HUSKY~\cite{han2026husky}, which models how board tilt sets the truck steering angle and uses that physics in whole-body control for pushing and lean steering. A skateboard is passively stable in roll and is steered by lean through its trucks. The wheel used here is a single, actively balanced wheel whose own hub loop answers lean with speed after a lag, and which yaws only through friction-gated impulses~\cite{harwani2026event}; a humanoid supplies those impulses with its body, and the rider must never fall off a vehicle that itself balances.

Residual RL learns a correction on top of a hand-designed controller~\cite{johannink2019residual,silver2018residual}. Curricula order tasks from easy to hard~\cite{bengio2009curriculum,narvekar2020curriculum,czarnecki2018mixmatch}, and automatic curricula sample tasks near the edge of competence~\cite{weng2020curriculum}. Constrained MDPs~\cite{altman1999constrained} and constrained policy optimization~\cite{achiam2017cpo} keep expected costs below a limit during training; trust-region methods bound the change of each update~\cite{schulman2015trust,schulman2017proximal}. Continual learning fights forgetting with weight penalties~\cite{kirkpatrick2017overcoming} or replay~\cite{rolnick2019experience}, and locally constrained policy optimization anchors the policy's outputs on old experiences while it improves on new ones~\cite{hamadanian2025online}. High-confidence policy improvement accepts a new policy only when a confidence bound on its performance clears a threshold~\cite{thomas2015high}, and finite-sample guarantees from stochastic simulation rollouts have been used to certify robot policies, with a multiple-hypothesis correction when several candidates are compared~\cite{vincent2024guarantees}. Our constraint combines these threads: it is a set of probability bounds on earlier skills, one per skill and friction cell, enforced by an exact acceptance test on fresh episodes~\cite{clopper1934use} at every kept checkpoint and every promotion, rather than by a penalty or a constraint on the update. Stacks of residual blocks with layer normalization have been scaled to great depth in goal-reaching RL~\cite{wang2025thousand,eysenbach2022contrastive,he2016resnet,ba2016layer,ramachandran2018swish}; growing a network by function-preserving transformations goes back to Net2Net~\cite{chen2016net2net}, and our identity-initialized blocks are an instance of it. What is new here is not any one of these parts. It is the formulation of a rider's manual as predicates, sign constraints, a safe set, and a tier order; a residual whose authority over the manual-based prior is earned, with a sign-retention property (Proposition~\ref{prop:sign}); and the use of function-preserving growth as the feasible start of each constrained stage, inside an acceptance test whose error is controlled across the whole ladder (Propositions~\ref{prop:identity}--\ref{prop:gate}). For navigation we keep a classical planner, A* on a costmap~\cite{hart1968astar}, a lookahead target as in pure pursuit~\cite{coulter1992purepursuit}, and a barrier-style speed filter~\cite{ames2017cbf}, while legged robots have also learned local navigation end to end~\cite{rudin2022advanced}.

\section{Problem Formulation: Learning from Instructions}\label{sec:problem}
\subsection{The rider and the plant}
The rider is a humanoid whose soles are fixed to the deck of a self-balancing wheel. The wheel's own hub loop keeps the deck level and is never commanded by the rider. The rider observes \(z\in\mathcal{Z}\) (deck attitude and rates, speed, yaw rate, center-of-mass error, joint state, and the task's target) and outputs \(u\in\mathcal{U}=[-1,1]^{m}\). A friction scale \(\eta\in\mathcal{H}\) changes the tire's contact. We write the closed loop as an episodic Markov decision process
\begin{equation}
\mathcal{M}_\eta=(\mathcal{Z},\mathcal{U},P_\eta,r_c,\gamma,T),
\label{eq:mdp}
\end{equation}
with transition kernel \(P_\eta\), skill reward \(r_c\), discount \(\gamma\), and horizon \(T\). \(P_\eta\) is the simulated plant, defined with the experimental setup; nothing in the formulation depends on its parameters.

\subsection{Instructions as predicates}
The manual is a finite set of instructions \(\mathcal{I}=\mathcal{I}_{\mathrm{skill}}\cup\mathcal{I}_{\mathrm{do}}\cup\mathcal{I}_{\mathrm{dont}}\) (Table~\ref{tab:manual}). None of them names a reward, a gain, or a timing law. We give each a formal role and nothing more.

A skill instruction (``ride to the ring and stop'') names a goal. For a skill \(c\in\mathcal{C}\) with difficulty \(\xi\in\Xi_c\) it is the pair
\begin{equation}
\iota_c=\big(G_c(\xi),\,F\big),
\label{eq:instr}
\end{equation}
where \(G_c(\xi)\subset\mathcal{Z}^{\ast}\) is a goal predicate on trajectories (every target reached, the last one held) and \(F\) is a failure predicate shared by all skills (a fall). For a trajectory, let \(T_G\) and \(T_F\) be the first times at which \(G_c\) and \(F\) hold. A task is \(\tau=(c,\xi,\eta)\).

A safety instruction (``don't lean past your stance'') is a state constraint. Together these define a safe set \(\mathcal{S}\) of lean states and commands, and the hard ones are enforced by the controller, not traded in the reward. ``Don't tip over'' is \(F\) itself. ``Don't attempt a harder skill before the easier one is safe'' is the tier constraint below.

An instruction on what to do (``lean forward to go'', ``twist toward the turn'') fixes only a sign. We write it as \(d_i=(x_i,y_i,\varsigma_i)\): an input channel \(x_i\), an outcome \(y_i\), and a sign \(\varsigma_i\in\{-1,+1\}\) of the effect of \(x_i\) on \(y_i\). It says nothing about the magnitude of the effect or when it arrives. A prior \(a_0\) is consistent with \(\mathcal{I}_{\mathrm{do}}\) if each of its terms moves its outcome in the stated direction; many priors are, and choosing one fixes gains that the manual leaves open. The residual has to learn the timing.

Finally, the order of the manual is a tier map \(\kappa:\mathcal{C}\to\{1,\ldots,K\}\), with \(\mathcal{C}_k=\kappa^{-1}(k)\) and \(\mathcal{C}_{\le k}=\bigcup_{j\le k}\mathcal{C}_j\). It orders skills and does not say how to execute them.

\begin{table}[t]
\caption{The manual as instructions, and the formal role each one plays.}
\label{tab:manual}
\centering
\footnotesize
\setlength{\tabcolsep}{4pt}
\begin{tabular}{>{\raggedright\arraybackslash}p{0.58\columnwidth}>{\raggedright\arraybackslash}p{0.34\columnwidth}}
\toprule
Instruction & Formal role \\
\midrule
\multicolumn{2}{l}{\emph{Do}} \\
Lean forward to go, back to brake & sign constraint \(d_1\) \\
Twist the hips toward the turn & sign constraint \(d_2\) \\
Lean into the twist & sign constraint \(d_3\) \\
Brake early; the board answers late & sign constraint \(d_4\) \\
Knees bent, weight over the wheel & stance reference of \(a_0\) \\
Stand sideways, as on a board & choice of stance \\
\midrule
\multicolumn{2}{l}{\emph{Don't (safety)}} \\
Don't lean past your stance & safe set \(\mathcal{S}\) \\
Don't ride faster than you can stop & soft constraint in \(\mathcal{S}\) \\
Don't tip over & failure predicate \(F\) \\
Don't attempt a harder skill before the easier one is safe & tier constraint \(\Pi_{k-1}\) \\
\midrule
\multicolumn{2}{l}{\emph{Skills}} \\
Stand; ride out and back; reach a ring; turn to it; ride a polygon & \(\iota_c=(G_c,F)\), ordered by \(\kappa\) \\
\bottomrule
\end{tabular}
\end{table}

\subsection{Success, failure, and the stage problem}
For a policy \(\pi(u\mid z,c)\) and a cell \((c,\eta)\), with \(\xi\) drawn from the skill's difficulty distribution, the success and fall probabilities are
\begin{equation}
\begin{aligned}
p_{c,\eta}(\pi)&=\Pr\nolimits_{\pi,P_\eta}\big[T_G<\min(T_F,T)\big],\\
f_{c,\eta}(\pi)&=\Pr\nolimits_{\pi,P_\eta}\big[T_F\le\min(T_G,T)\big],
\end{aligned}
\label{eq:pf}
\end{equation}
and the return of skill \(c\) is \(J_c(\pi)=\mathbb{E}_{\xi,\eta}\mathbb{E}_{\pi,P_\eta}\big[\sum_{t<T}\gamma^t r_c(z_t,u_t)\big]\). Each cell \(i=(c,\eta)\) carries its own certificate, a success floor \(\sigma_i\) and a fall ceiling \(\phi_i\), fixed together with the cell's test distribution when the cell is first certified and never changed afterward. With the cumulative set of obligations \(\mathcal{I}_j=\mathcal{C}_{\le j}\times\mathcal{H}\), the set of policies that keep every certificate up to tier \(j\) is
\begin{equation}
\Pi_{j}=\Big\{\pi:\ p_{i}(\pi)\ge\sigma_{i},\ f_{i}(\pi)\le\phi_{i}\ \ \forall\, i\in\mathcal{I}_j\Big\},
\label{eq:feasible}
\end{equation}
with \(\Pi_0\) the set of all policies. After tier \(k-1\) has been certified, stage \(k\) is the constrained problem
\begin{equation}
\max_{\pi\in\Pi_{k-1}}\ \ \mathbb{E}_{c\sim\nu_k}\big[J_c(\pi)\big],
\label{eq:stage}
\end{equation}
where \(\nu_k\) is the training distribution over skills, with mass \(1-\rho\) on \(\mathcal{C}_k\) and mass \(\rho\) on \(\mathcal{C}_{<k}\). It is a constrained MDP~\cite{altman1999constrained} whose constraints are probabilities of events rather than expected costs, one per earlier cell. A learner solves the instruction set if it returns, for every \(k\), a policy in \(\Pi_k\). We want more: every policy the learner keeps while it trains stage \(k\) should already lie in \(\Pi_{k-1}\), so that no earlier skill is lost on the way.

The probabilities in~\eqref{eq:pf} cannot be computed. They can only be estimated from episodes, so every claim of feasibility below is a statistical statement, made with a stated confidence and under the simulated distribution \(P_\eta\).

\section{Method: Deep RL with Retained Skills}\label{sec:method}
\begin{figure*}[t]
\centering
\begin{tikzpicture}[x=1cm, y=1cm, font=\scriptsize, line cap=round, line join=round,
  lbl/.style={font=\fontsize{6.5}{7.5}\selectfont, text=eaaDark, inner sep=1pt},
  ttl/.style={eaa title=eaaDark, font=\footnotesize}]
\def\yb{0.5}\def\yt{6.0}
\def\xPa{0}    \def\xPb{3.4}     %
\def\xMa{4.25} \def\xMb{7.65}    %
\def\xLa{8.5}  \def\xLb{11.1}    %
\def\xGa{11.95}\def\xGb{18.0}    %
\def\yA{3.75}                    %
\useasboundingbox (-0.05,-1.25) rectangle (18.05,8.8);
\node[eaa box=eaaDark, minimum width=3.4cm,  minimum height={(\yt-\yb)*1cm}] (prior) at (\xPa,\yb) {};
\node[eaa box=eaaDark, minimum width=6.85cm, minimum height=1.0cm]  (coach) at (\xMa,5.0) {};
\node[eaa box=eaaDark, minimum width=3.4cm,  minimum height=1.4cm]  (blend) at (\xMa,3.05) {};
\node[eaa box=eaaDark, minimum width=3.4cm,  minimum height=2.05cm] (pol)   at (\xMa,\yb) {};
\node[eaa box=eaaDark, minimum width=2.6cm,  minimum height=3.95cm] (plant) at (\xLa,\yb) {};
\node[eaa box=eaaDark, minimum width=6.05cm, minimum height=4.05cm]  (gate)  at (\xGa,1.95) {};
\node[eaa box=eaaDark, minimum width=6.05cm, minimum height=2.3cm] (prom)  at (\xGa,-0.75) {};
\node[ttl] at (\xPa+0.12,\yt-0.12) {Prior $a_0(z)$: the manual};
\node[eaa txt, anchor=north west, text=eaaDark!80] at (\xPa+0.12,\yt-0.45) {Tier 0, hand-coded, not learned};
\pic at (\xPa+0.15,4.95) {eaa servo};
\node[eaa txt, anchor=west] at (\xPa+1.02,4.95) {lean $\to$ speed servo};
\pic at (\xPa+0.13,4.38) {eaa pulse};
\node[eaa txt, anchor=west] at (\xPa+1.02,4.48) {twist $\to$ heading pulse};
\draw[eaaDark!30, line width=0.5pt] (\xPa+0.12,4.1) -- (\xPb-0.12,4.1);
\node[eaa txt, anchor=north west, font=\fontsize{6}{7}\selectfont] at (\xPa+0.12,3.98) {stance map: crouch, CoM over axle};
\node[eaa txt, anchor=north west, font=\fontsize{6}{7}\selectfont] at (\xPa+0.12,3.72) {\textbf{don'ts}: lean band, fall limits};
\node[inner sep=0pt, anchor=south] at (\xPa+0.95,0.92) {\includegraphics[height=2.45cm]{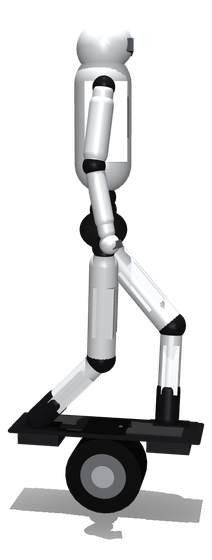}};
\node[inner sep=0pt, anchor=south] at (\xPa+2.45,0.92) {\includegraphics[height=2.45cm]{fig/eaa/stance-sideways.png}};
\node[lbl] at (\xPa+0.95,0.72) {forward};
\node[lbl] at (\xPa+2.45,0.72) {sideways};
\node[ttl] at (\xMa+0.12,5.88) {Frontier coach};
\node[eaa txt, anchor=north west, font=\fontsize{6.5}{7.5}\selectfont] at (\xMa+0.12,5.45) {task $\tau\sim p_k$: competence frontier $+$ replay of tiers $<k$};
\node[eaa tile, anchor=east] at (\xLb-0.1,5.5) {\includegraphics[height=0.86cm]{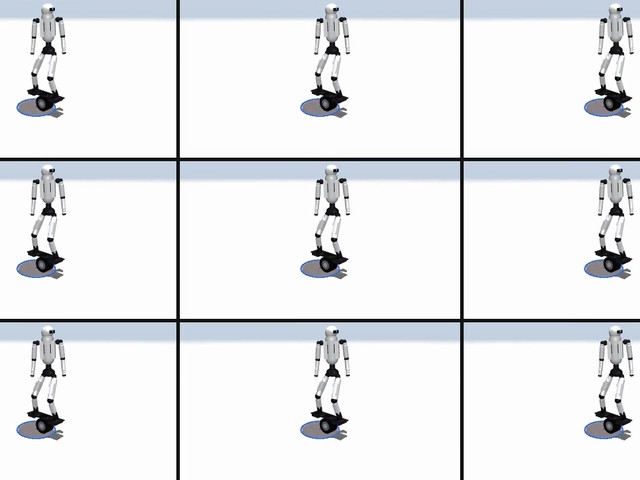}};
\node[ttl] at (\xMa+0.12,4.33) {Authority blend};
\node[font=\footnotesize, text=eaaDark] at ({(\xMa+\xMb)/2},3.75) {$a=s_k\,a_0+g_k\,\Delta(u)$};
\node[eaa txt, anchor=west] at (\xMa+0.12,3.3) {lean inside the band};
\pic at (\xMb-0.9,3.3) {eaa band};
\node[ttl] at (\xMa+0.12,2.43) {Residual $\pi_\theta(u\mid z,c)$};
\begin{scope}[shift={(\xMa+0.42,1.6)}, scale=1.1, transform shape]
  \foreach \i in {0,...,3}{\fill[eaaMid] (0,{0.02+\i*0.07}) rectangle ++(0.1,0.055);}
  \foreach \i in {0,...,2}{\draw[eaaDark, line width=0.4pt] (0,{-0.24+\i*0.07}) rectangle ++(0.1,0.055);}
  \fill[eaaDark] (0,{-0.24+0.07}) rectangle ++(0.1,0.055);
  \node[eaa note, text=eaaDark, anchor=east] at (-0.02,0.15) {$z$};
  \node[eaa note, text=eaaDark, anchor=east] at (-0.02,-0.15) {$c$};
  \draw[eaaDark, line width=0.7pt, -{Stealth[length=1.1mm,width=1.0mm]}] (0.15,0) -- (0.32,0);
  \pic at (0.42,0) {eaa block};
  \pic at (0.98,0) {eaa block};
  \pic[dash pattern=on 1.2pt off 0.8pt] at (1.54,0) {eaa block};
  \draw[eaaDark, line width=0.7pt, -{Stealth[length=1.1mm,width=1.0mm]}] (2.0,0) -- (2.17,0);
  \foreach \i in {0,...,4}{\fill[eaaMid] (2.22,{-0.17+\i*0.07}) rectangle ++(0.1,0.055);}
  \node[eaa note, text=eaaDark, anchor=west] at (2.36,0) {$u$};
\end{scope}
\node[eaa txt, anchor=west] at (\xMa+0.12,0.95) {$D_k$ blocks, $4D_k$ Dense layers};
\node[lbl, anchor=west, text=eaaDark!80] at (\xMa+0.12,0.7) {dashed: inserted at promotion};
\node[ttl] at (\xLa+0.12,4.33) {Plant (MuJoCo)};
\node[inner sep=0pt, anchor=south east] (hero) at (\xLb-0.12,0.62) {\includegraphics[height=3.0cm]{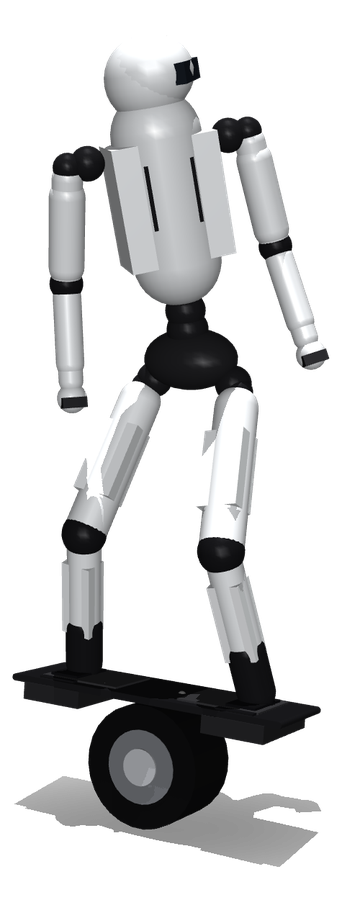}};
\coordinate (hub)   at ($(hero.south west)+(0.41*1.146,0.148*3.0)$);
\coordinate (deck)  at ($(hero.south west)+(0.09*1.146,0.24*3.0)$);
\coordinate (torso) at ($(hero.south west)+(0.3*1.146,0.75*3.0)$);
\draw[eaaDark, line width=1.0pt, -{Stealth[length=1.3mm,width=1.2mm]}]
  ($(hub)+(200:0.3)$) arc[start angle=200, end angle=-60, radius=0.3];
\node[eaa txt, anchor=west] (lh) at (\xLa+0.12,3.15) {humanoid};
\draw[eaaDark!45, line width=0.55pt] (lh.east) -- (torso);
\node[eaa txt, anchor=west] (lw) at (\xLa+0.12,1.75) {wheel};
\draw[eaaDark!45, line width=0.55pt] (lw.east) -- (deck);
\node[eaa txt, anchor=west] (ll) at (\xLa+0.12,1.2) {hub loop};
\draw[eaaDark!45, line width=0.55pt] (ll.east) -- ($(hub)+(190:0.3)$);
\node[ttl] at (\xGa+0.12,\yt-0.12) {Certified gate $G_k$};
\node[eaa txt, anchor=north west] at (\xGa+0.12,\yt-0.45) {fresh held-out episodes, every skill $\times$ friction $\eta$};
\def\tW{1.03}\def\tH{0.77}\def\tG{0.06}\def\gx{13.2}\def\gy{5.08}
\node[lbl, anchor=east] at (\gx-0.08,\gy+0.12) {$\eta$};
\foreach \e [count=\j from 0] in {0.6,0.8,1.0,1.2}{
  \node[lbl] at ({\gx+\tW/2+\j*(\tW+\tG)},\gy+0.12) {$\e$};
}
\node[eaa txt, anchor=east] at (\gx-0.08,{\gy-\tH/2-0*(\tH+\tG)}) {reach};
\node[eaa tile, anchor=north west] at ({\gx+0*(\tW+\tG)},{\gy-0*(\tH+\tG)})
  {\includegraphics[width=\tW cm, height=\tH cm]{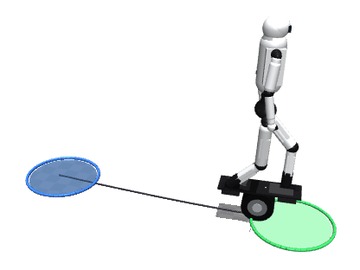}};
\pic at ({\gx+0*(\tW+\tG)+0.12},{\gy-0*(\tH+\tG)-0.12}) {eaa ok};
\node[eaa tile, anchor=north west] at ({\gx+1*(\tW+\tG)},{\gy-0*(\tH+\tG)})
  {\includegraphics[width=\tW cm, height=\tH cm]{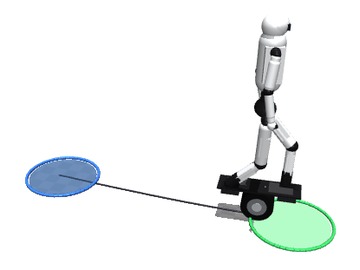}};
\pic at ({\gx+1*(\tW+\tG)+0.12},{\gy-0*(\tH+\tG)-0.12}) {eaa ok};
\node[eaa tile, anchor=north west] at ({\gx+2*(\tW+\tG)},{\gy-0*(\tH+\tG)})
  {\includegraphics[width=\tW cm, height=\tH cm]{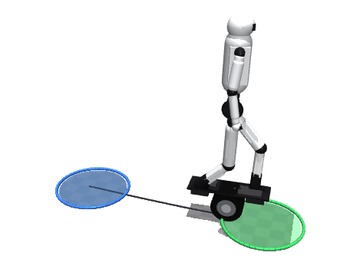}};
\pic at ({\gx+2*(\tW+\tG)+0.12},{\gy-0*(\tH+\tG)-0.12}) {eaa ok};
\node[eaa tile, anchor=north west] at ({\gx+3*(\tW+\tG)},{\gy-0*(\tH+\tG)})
  {\includegraphics[width=\tW cm, height=\tH cm]{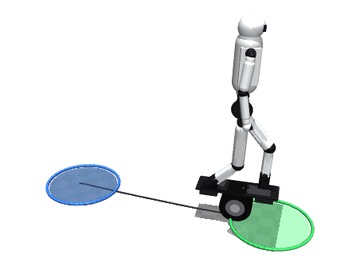}};
\pic at ({\gx+3*(\tW+\tG)+0.12},{\gy-0*(\tH+\tG)-0.12}) {eaa ok};
\node[eaa txt, anchor=east] at (\gx-0.08,{\gy-\tH/2-1*(\tH+\tG)}) {sprint};
\node[eaa tile, anchor=north west] at ({\gx+0*(\tW+\tG)},{\gy-1*(\tH+\tG)})
  {\includegraphics[width=\tW cm, height=\tH cm]{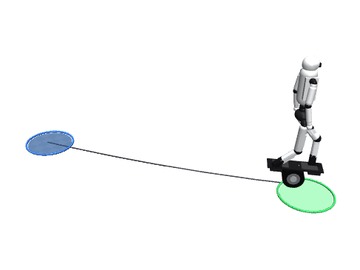}};
\pic at ({\gx+0*(\tW+\tG)+0.12},{\gy-1*(\tH+\tG)-0.12}) {eaa ok};
\node[eaa tile, anchor=north west] at ({\gx+1*(\tW+\tG)},{\gy-1*(\tH+\tG)})
  {\includegraphics[width=\tW cm, height=\tH cm]{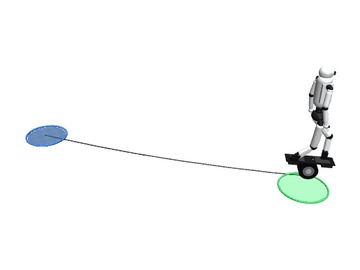}};
\pic at ({\gx+1*(\tW+\tG)+0.12},{\gy-1*(\tH+\tG)-0.12}) {eaa ok};
\node[eaa tile, anchor=north west] at ({\gx+2*(\tW+\tG)},{\gy-1*(\tH+\tG)})
  {\includegraphics[width=\tW cm, height=\tH cm]{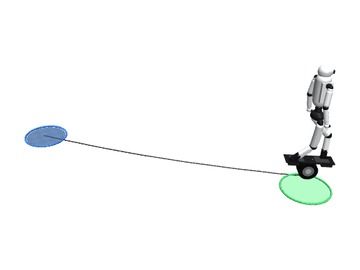}};
\pic at ({\gx+2*(\tW+\tG)+0.12},{\gy-1*(\tH+\tG)-0.12}) {eaa ok};
\node[eaa tile, anchor=north west] at ({\gx+3*(\tW+\tG)},{\gy-1*(\tH+\tG)})
  {\includegraphics[width=\tW cm, height=\tH cm]{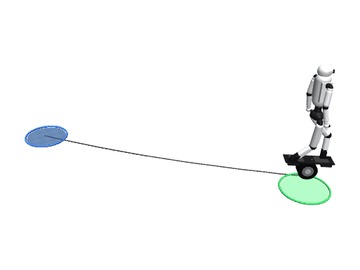}};
\pic at ({\gx+3*(\tW+\tG)+0.12},{\gy-1*(\tH+\tG)-0.12}) {eaa ok};
\node[eaa txt, anchor=east] at (\gx-0.08,{\gy-\tH/2-2*(\tH+\tG)}) {turn};
\node[eaa tile, anchor=north west] at ({\gx+0*(\tW+\tG)},{\gy-2*(\tH+\tG)})
  {\includegraphics[width=\tW cm, height=\tH cm]{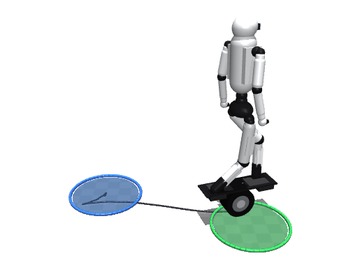}};
\pic at ({\gx+0*(\tW+\tG)+0.12},{\gy-2*(\tH+\tG)-0.12}) {eaa ok};
\node[eaa tile, anchor=north west] at ({\gx+1*(\tW+\tG)},{\gy-2*(\tH+\tG)})
  {\includegraphics[width=\tW cm, height=\tH cm]{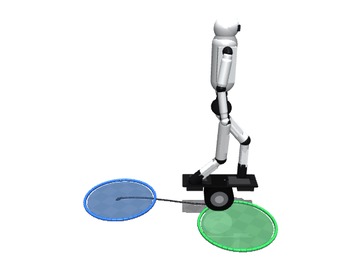}};
\pic at ({\gx+1*(\tW+\tG)+0.12},{\gy-2*(\tH+\tG)-0.12}) {eaa ok};
\node[eaa tile, anchor=north west] at ({\gx+2*(\tW+\tG)},{\gy-2*(\tH+\tG)})
  {\includegraphics[width=\tW cm, height=\tH cm]{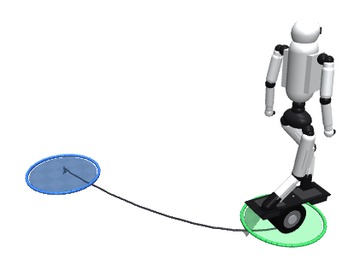}};
\pic at ({\gx+2*(\tW+\tG)+0.12},{\gy-2*(\tH+\tG)-0.12}) {eaa ok};
\node[eaa tile, anchor=north west] at ({\gx+3*(\tW+\tG)},{\gy-2*(\tH+\tG)})
  {\includegraphics[width=\tW cm, height=\tH cm]{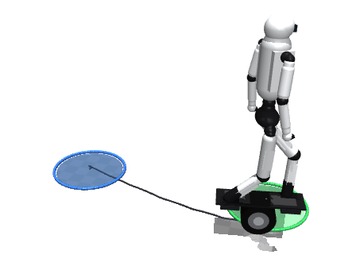}};
\pic at ({\gx+3*(\tW+\tG)+0.12},{\gy-2*(\tH+\tG)-0.12}) {eaa ok};
\node[eaa txt, anchor=west] at (\xGa+0.12,2.27) {lower bound $\underline p_{i}\ge\sigma_{i}$ in every cell};
\pic at (\xGb-1.75,2.27) {eaa bound};
\node[ttl] at (\xGa+0.12,1.43) {Promote $k\!\to\!k{+}1$ and copy the weights forward};
\begin{scope}[shift={(\xGa+0.15,0.68)}]
  \fill[eaaMid] (0,0) rectangle (0.09,0.1) (0.12,0) rectangle (0.21,0.24);
  \node[eaa txt, anchor=west] at (0.26,0.1) {$g_k\!\uparrow$};
  \fill[eaaDark] (0.85,0) rectangle (0.94,0.24) (0.97,0) rectangle (1.06,0.1);
  \node[eaa txt, anchor=west] at (1.11,0.1) {$s_k\!\downarrow$};
  \foreach \i in {0,...,3}{\draw[eaaDark, fill=eaaLight, line width=0.4pt] ({1.72+0.13*\i},0.05) rectangle ++(0.1,0.1);}
  \node[eaa txt, anchor=west] at (2.25,0.1) {$D_k\!\uparrow$};

\end{scope}

\begin{scope}[nb/.style={draw=eaaDark, line width=0.9pt, rounded corners=2pt, fill=white, align=center,
    font=\fontsize{6.5}{7.6}\selectfont, text=eaaDark, anchor=south west, minimum height=0.82cm, inner sep=2pt}]
\node[nb, minimum width=3.2cm, minimum height=1.45cm] (n1) at (0.15,6.85) {Scene: obstacles, waypoints\\[1pt]\includegraphics[height=0.95cm]{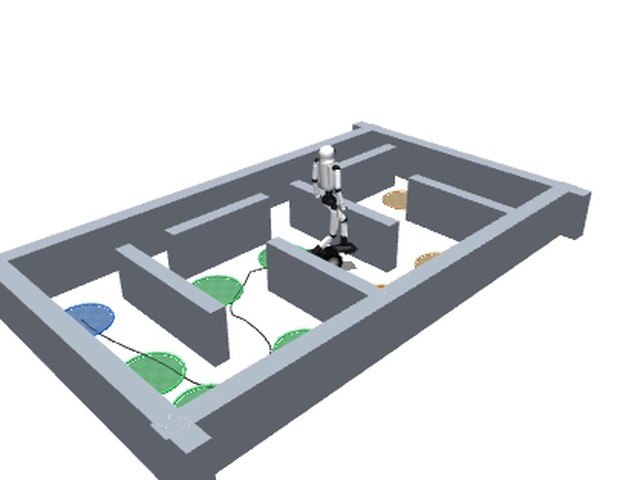}\,\includegraphics[height=0.95cm]{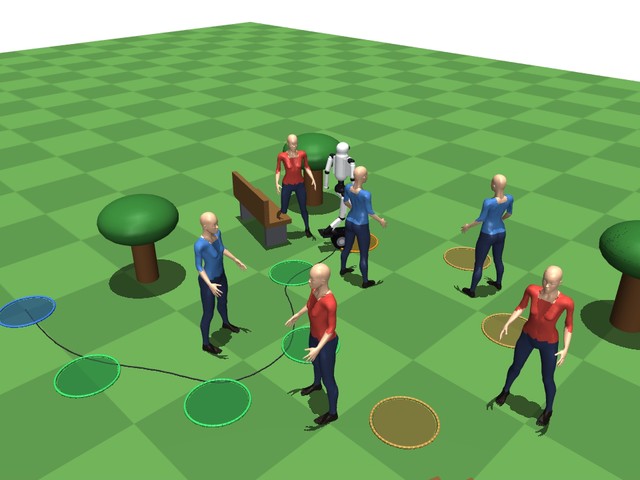}};
\node[nb, minimum width=3.2cm] (n2) at (3.80,7.16) {Planner\\A$^\ast$ with clearance cost};
\node[nb, minimum width=3.2cm] (n3) at (7.45,7.16) {Speed profile\\curvature, braking lag};
\node[nb, minimum width=3.2cm] (n4) at (11.10,7.16) {Carrot on the path\\stop, turn in place, go};
\node[nb, minimum width=3.2cm] (n5) at (14.75,7.16) {Footprint filter\\speed and turn caps};
\foreach \u/\v in {n1/n2,n2/n3,n3/n4,n4/n5}{\draw[eaa arrow] (\u.east) -- (\v.west);}
\end{scope}
\begin{scope}[on background layer]
\fill[eaaLight!60, rounded corners=3pt] (0.0,6.72) rectangle (18.0,8.72);
\end{scope}
\node[ttl] at (0.12,8.64) {Navigation layer: added to a trained rider, weights unchanged};
\draw[eaa arrow] (1.7,6.72) -- node[lbl, right=2pt, pos=0.5] {target $p$, speed and turn caps} (1.7,\yt);
\node[eaa tile, anchor=south east] (pp) at (\xGb-0.15,-0.62) {\includegraphics[height=1.5cm]{fig/eaa/sim-pose-pro.jpg}};
\node[eaa tile, anchor=south east] (pb) at ($(pp.south west)+(-0.35,0)$) {\includegraphics[height=1.5cm]{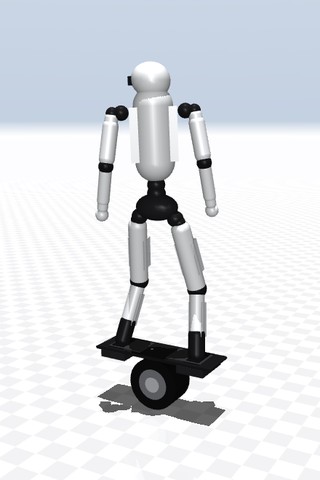}};
\draw[eaa arrow, line width=0.9pt] ($(pb.east)+(0.02,0)$) -- ($(pp.west)+(-0.02,0)$);
\node[eaa txt, anchor=north west, font=\fontsize{6.5}{7.6}\selectfont] at (\xGa+0.15,0.35) {example: posture authority,\\basic crouch $\to$ pro target};

\draw[eaa arrow] (\xPb,\yA) -- node[lbl, above] {$a_0$} (\xMa,\yA);
\draw[eaa arrow] (\xMb,\yA) -- node[lbl, above] {$a$} (\xLa,\yA);
\draw[eaa arrow] ({(\xMa+\xMb)/2},2.55) -- node[lbl, right] {$u$} ({(\xMa+\xMb)/2},3.05);
\draw[eaa arrow] (\xLa,1.55) -- node[lbl, above] {$z,\ r$} (\xMb,1.55);
\draw[eaa arrow] (\xLb,\yA) -- node[lbl, above, font=\fontsize{5.5}{6}\selectfont] {rollouts} (\xGa,\yA);
\draw[eaa arrow] ({\xLb-0.65},5.0) -- node[lbl, right] {$\tau$} ({\xLb-0.65},4.45);
\draw[eaa arrow, dash pattern=on 2.8pt off 1.6pt] (\xGa,5.45) -- node[lbl, above] {fail} (\xLb,5.45);
\draw[eaa arrow] ({\xGa+4.6},1.95) -- node[lbl, right=2pt] {pass} ({\xGa+4.6},1.55);
\draw[eaa arrow] ({\xGa+1.2},-0.75) -- ({\xGa+1.2},-0.98) -- node[lbl, above, pos=0.45] {next tier starts from the promoted policy} ({(\xMa+\xMb)/2},-0.98) -- ({(\xMa+\xMb)/2},\yb);
\end{tikzpicture}
\caption{System and training loop. Top: the navigation layer plans a clearance-aware path, sets speed from curvature and braking lag, stops to turn in place where the heading error is large, and caps speed and turn rate near obstacles; it passes a target and caps to a trained rider without changing its weights. Middle: the rider. The prior, hand-coded from the manual, turns a speed command into lean and a heading command into a twist pulse with synchronized side lean, and a stance map holds the body over the axle. The residual policy is blended with it inside a fixed band, with prior weight $s_k$, residual authority $g_k$, and residual depth $D_k$ set by the current tier $k$. The frontier coach draws tasks at the edge of competence and replays lower tiers. The certified gate $G_k$ tests held-out episodes; a failed gate returns to training, and a pass promotes the tier, which raises $g_k$ and $D_k$, lowers $s_k$, and copies the weights forward. Embedded MuJoCo renders: a held-out maze and park (navigation), nine training worlds run at once (coach), and the basic crouch next to the pro target pose as an example of promoted authority (promote). Signals: $a_0$ prior command, $u$ residual, $a$ blended command, $z$ observation, $r$ reward, $\tau$ task. The gate tiles are final frames of one episode per skill and friction scale, and the check marks are illustrative: the certified gate was not run in this paper.}
\label{fig:system}
\end{figure*}

Earned-Authority Apprenticeship (EAA) answers~\eqref{eq:stage} with five parts: a prior that satisfies the sign instructions, a band that limits the residual's authority and contains a shield for the safe set, identity-initialized network growth, an acceptance filter on training checkpoints, and a certified gate at the end of each tier (Fig.~\ref{fig:system}). Each part answers one question that~\eqref{eq:stage} raises, and each answer is a statement we prove:
\begin{equation}
\begin{aligned}
&\underbrace{a_0\models\mathcal{I}_{\mathrm{do}}}_{\text{Prop.~\ref{prop:sign}}}
\;\to\;
\underbrace{\ell\in\mathcal{S}}_{\text{Prop.~\ref{prop:lean}}}
\;\to\;
\underbrace{\pi_k^{(0)}\in\Pi_{k-1}}_{\text{Prop.~\ref{prop:identity}}}\\[2pt]
&\;\to\;
\underbrace{\theta^{\mathrm{acc}}\in\Pi_{k-1}}_{\text{Props.~\ref{prop:retain},\ref{prop:power}}}
\;\to\;
\underbrace{\pi_k^{\star}\in\Pi_{k}}_{\text{Prop.~\ref{prop:gate}}}.
\end{aligned}
\label{eq:chain}
\end{equation}
The manual's sign rules hold while the residual's authority is small; the lean never leaves the safe set; each tier starts feasible; every policy kept during a tier is feasible for the earlier tiers, and a good one is kept with high probability; and the promoted policy is feasible for all tiers so far.

\subsection{Authority band and shield}
The prior \(a_0(z)\) is hand-coded from \(\mathcal{I}_{\mathrm{do}}\): a speed servo realized as lean, a heading servo realized as a hip-twist pulse with a synchronized side lean, and a stance controller \(\tau_{\mathrm{pd}}\) that holds a crouch and keeps the center of mass over the axle. The residual \(\Delta_\theta(u)\), \(u\sim\pi_\theta(\cdot\mid z,c)\), acts inside a band. With prior weight \(s_k\in(0,1]\) and residual authority \(g_k\in[0,1]\) at tier \(k\), target \(p\), heading error \(e\), pulse phase \(p_t\in[0,1]\), and lean side \(s_\pm=\pm1\),
\begin{equation}
\begin{aligned}
v_{\mathrm{cmd}} &= s_k\,v_{\mathrm{servo}}(p,v)+\beta_v\,g_k\,u_0,\\
u_{\psi} &= \mathrm{clip}\big(-k_e\,s_k\,e + \beta_\psi\,g_k\,u_1,\,-1,\,1\big),\\
q_{\mathrm{yaw}} &= A_\psi\,u_{\psi}\,p_t,\\
\lambda_{\mathrm{lat}} &= \beta_\lambda\big(s_k\,s_{\pm}|u_{\psi}|\,p_t + g_k\,u_2\big),\\
\tau &= \tau_{\mathrm{pd}}(z;q_{\mathrm{ref}}) + \beta_\tau\,g_k\,\tau_{\max}\odot u_{3:}.
\end{aligned}
\label{eq:band}
\end{equation}
The commanded speed becomes a fore--aft lean target through the shield
\begin{equation}
\ell^{\ast}=\mathrm{Proj}_{[\ell_{\mathrm{lo}},\ell_{\mathrm{hi}}]}\big(\ell_{\mathrm{eq}}+k_\ell\,(v-v_{\mathrm{cmd}})\big),\qquad
\ell^{+}=\ell+\alpha\,(\ell^{\ast}-\ell),
\label{eq:shield}
\end{equation}
with \(\alpha\in(0,1]\). The interval \([\ell_{\mathrm{lo}},\ell_{\mathrm{hi}}]\) is the lean part of \(\mathcal{S}\). The gains are listed with the experimental setup.

\begin{proposition}[Shield]\label{prop:lean}
If \(\ell\in[\ell_{\mathrm{lo}},\ell_{\mathrm{hi}}]\) at the start of an episode, then \(\ell\) stays in \([\ell_{\mathrm{lo}},\ell_{\mathrm{hi}}]\) for every residual sequence \(u_t\in\mathcal{U}\), every authority \(g_k\), and every prior weight \(s_k\).
\end{proposition}
\begin{proof}
By~\eqref{eq:shield}, \(\ell^{\ast}\) lies in the interval whatever \(u\), \(g_k\), and \(s_k\) are, and \(\ell^{+}\) is a convex combination of \(\ell\) and \(\ell^{\ast}\). Induction on \(t\) completes the proof.
\end{proof}
The shield bounds the lean state only. It does not bound the fall probability, the speed, or the stopping distance; the residual can still add speed through \(v_{\mathrm{cmd}}\). Falls are handled by \(F\), by terminating the episode, and by the certificates below.

The shield limits where the residual can take the lean. Authority limits how far the residual can take the \emph{manual}. We say the blend \emph{preserves} rule \(d_i\) at \(z\) if the blended command on channel \(x_i\) has the sign of the prior's term on that channel, so that its effect on \(y_i\) keeps the sign \(\varsigma_i\) the manual states. The prior preserves every rule by construction; the question is when the blend still does.

\begin{proposition}[The manual survives limited authority]\label{prop:sign}
At tier \(k\), for every residual \(u\in\mathcal{U}\), the commanded speed has the sign of the prior's speed command whenever
\begin{equation}
\beta_v\,g_k\ <\ s_k\,\lvert v_{\mathrm{servo}}(p,v)\rvert ,
\label{eq:sign}
\end{equation}
and the commanded twist \(u_\psi\) has the sign of the prior's twist \(-k_e s_k e\) whenever \(\beta_\psi g_k<s_k k_e\lvert e\rvert\). Conversely, if \(\beta_v g_k>s_k\lvert v_{\mathrm{servo}}\rvert\), there is a \(u_0\in[-1,1]\) that reverses the sign of \(v_{\mathrm{cmd}}\).
\end{proposition}
\begin{proof}
From~\eqref{eq:band}, \(v_{\mathrm{cmd}}=s_k v_{\mathrm{servo}}+\beta_v g_k u_0\) with \(\lvert\beta_v g_k u_0\rvert\le\beta_v g_k\). If~\eqref{eq:sign} holds, \(\lvert\beta_v g_k u_0\rvert<\lvert s_k v_{\mathrm{servo}}\rvert\), so the sum has the sign of \(s_k v_{\mathrm{servo}}\). The twist argument is the same before the clip, and the clip preserves sign. For the converse, take \(u_0=-\mathrm{sign}(v_{\mathrm{servo}})\).
\end{proof}
Proposition~\ref{prop:sign} is what ``earned authority'' means formally. Below the threshold \(g_k^{\dagger}(z)=s_k\lvert v_{\mathrm{servo}}\rvert/\beta_v\), the residual can change \emph{how much} the rider leans and \emph{when}, which the manual leaves open, but not \emph{which way}, which the manual fixes. Above it, the residual may overrule the manual, and the schedule grants that only after a gate. Since \(g_k\) rises and \(s_k\) falls with \(k\), the region of states in which the manual is binding, \(\{z:\lvert v_{\mathrm{servo}}(z)\rvert>\beta_v g_k/s_k\}\), shrinks monotonically along the ladder. Near a stop, where \(v_{\mathrm{servo}}\to0\), the manual is never binding; that is where its timing is least reliable and the residual is most needed.

\subsection{A feasible start for every tier}
The residual's mean and value networks are stacks of \(D_k\) residual blocks \(h\mapsto h+F_j(h)\), each \(F_j\) applying Dense, LayerNorm, and Swish four times~\cite{wang2025thousand}. Blocks added at promotion have zero last Dense weights and bias and zero last LayerNorm shift.

\begin{proposition}[Feasible start]\label{prop:identity}
Let \(\pi^{\star}_{k-1}\in\Pi_{k-1}\) and let \(\pi_k^{(0)}\) be obtained from it by inserting such blocks, carrying the observation normalizer over, and keeping \((g,s)=(g_{k-1},s_{k-1})\) in~\eqref{eq:band}. Then \(\pi_k^{(0)}(\cdot\mid z,c)=\pi^{\star}_{k-1}(\cdot\mid z,c)\) for all \((z,c)\), so \(p_{c,\eta}\) and \(f_{c,\eta}\) are unchanged in every cell and \(\pi_k^{(0)}\in\Pi_{k-1}\). The stage problem~\eqref{eq:stage} is feasible at its first iterate.
\end{proposition}
\begin{proof}
With zero Dense weights and bias the last pre-activation is zero; LayerNorm maps a constant vector to its shift, which is zero, and \(\mathrm{Swish}(0)=0\). Hence \(F_j\equiv0\) and each new block is the identity, so the network function and the action distribution are unchanged. With the same band parameters and normalizer, the closed loop under \(P_\eta\) is the same Markov chain, so the probabilities in~\eqref{eq:pf} are equal.
\end{proof}
Raising \(g\) or lowering \(s\) changes the closed loop even when the network does not change. The schedule change of a new tier is therefore applied as an ordinary candidate update and must pass the acceptance test below, like any other.

\subsection{Acceptance-filtered updates}
Policy-gradient updates do not respect~\eqref{eq:feasible}. PPO clips the likelihood ratio of each update~\cite{schulman2017proximal}, but over a stage the policy can drift far from \(\pi_{k-1}^\star\), and replay with probability \(\rho\) only biases the gradient toward old skills. Neither constrains the policy that is kept. EAA trains in rounds and keeps a round's result only if it is shown, on fresh episodes, to remain feasible. The construction follows high-confidence policy improvement~\cite{thomas2015high}, which accepts a new policy only when a confidence bound clears a threshold, and the rollout-based performance guarantees of~\cite{vincent2024guarantees}; here the bounds are on the probabilities that define~\eqref{eq:feasible}, one per certified cell.

Let \(\theta^{\mathrm{acc}}\) be the last accepted parameters, initialized from Proposition~\ref{prop:identity}. A round runs PPO from \(\theta^{\mathrm{acc}}\) and proposes a candidate \(\theta'\), the best checkpoint of the round on selection episodes. Decision \(t\) tests the candidate's noise-free policy \(D_t\) on a required set \(\mathcal{B}_t\): \(\mathcal{B}_t=\mathcal{I}_{k-1}\) for an ordinary update at tier \(k\), and \(\mathcal{B}_t=\mathcal{I}_k\) for promotion. In each cell \(i\in\mathcal{B}_t\) it draws \(n_i\) fresh episodes from that cell's test distribution, independently of all training and selection data. With \(m_i\) successes and \(\ell_{f,i}\) falls, the one-sided Clopper--Pearson bounds~\cite{clopper1934use} at tail level \(\alpha_t\) are
\begin{equation}
\begin{aligned}
\underline p_i&=\mathrm{B}^{-1}_{\alpha_t}(m_i,\,n_i-m_i+1),\\
\overline f_i&=\mathrm{B}^{-1}_{1-\alpha_t}(\ell_{f,i}+1,\,n_i-\ell_{f,i}),
\end{aligned}
\label{eq:cp}
\end{equation}
where \(\mathrm{B}^{-1}_q(a,b)\) is the \(q\)-quantile of the Beta\((a,b)\) distribution (with \(\underline p_i=0\) if \(m_i=0\) and \(\overline f_i=1\) if \(\ell_{f,i}=n_i\)). An ordinary update is accepted, \(\theta^{\mathrm{acc}}\leftarrow\theta'\), if and only if
\begin{equation}
\underline p_i\ \ge\ \sigma_i
\quad\text{and}\quad
\overline f_i\ \le\ \phi_i
\qquad\text{for every } i\in\mathcal{I}_{k-1}.
\label{eq:accept}
\end{equation}
Otherwise \(\theta'\) is discarded and the next round starts again from \(\theta^{\mathrm{acc}}\). The deployable policy at any time is \(\pi_{\theta^{\mathrm{acc}}}\).

\begin{proposition}[Retention]\label{prop:retain}
At each decision \(t\), condition on the past, and let the candidate \(D_t\), the required set \(\mathcal{B}_t\), the sample counts \(n_i\), and a level \(\alpha_t\) be fixed given the past, with \(\sum_t\alpha_t\le\delta\) almost surely. Let the episodes within each cell be conditionally i.i.d.\ draws from that cell's test distribution, and accept only if every bound~\eqref{eq:cp} at level \(\alpha_t\) meets its threshold. Then
\begin{equation}
\begin{aligned}
\Pr\big\{&\exists t \text{ accepted},\ \exists i\in\mathcal{B}_t:\\
&p_i(D_t)<\sigma_i\ \text{or}\ f_i(D_t)>\phi_i\big\}\ \le\ \delta .
\end{aligned}
\label{eq:retain}
\end{equation}
In particular, with probability at least \(1-\delta\), every checkpoint accepted at tier \(k\) lies in \(\Pi_{k-1}\) and every promoted policy lies in \(\Pi_k\).
\end{proposition}
\begin{proof}
Let \(E_t\) be the event that decision \(t\) accepts a candidate that violates some component in \(\mathcal{B}_t\). Given the past, if \(D_t\) is feasible on \(\mathcal{B}_t\), then \(E_t\) is empty. Otherwise, choose the first truly violated component, a success probability or a fall probability of some cell, in a fixed ordering. Acceptance implies that this component's one-sided bound misses its true parameter, and since the Clopper--Pearson bounds are exact, this has conditional probability at most \(\alpha_t\). Hence \(\Pr[E_t\mid\text{past}]\le\alpha_t\). Taking expectations and summing over decisions gives \(\Pr[\cup_t E_t]\le\mathbb{E}\sum_t\alpha_t\le\delta\). The argument uses one bound per decision, so dependence between cells, or between the success and fall outcomes of the same episodes, does not affect it.
\end{proof}

Proposition~\ref{prop:retain} is an intersection--union test: it controls the joint decision, so the error budget is split over decisions only, for example \(\alpha_t=\delta/N\) for at most \(N\) decisions fixed before training, and not over cells and outcomes. Splitting it further, \(\alpha_t=\delta/(2N|\mathcal{B}_t|)\) by Bonferroni, is also valid and additionally makes every reported interval cover its parameter simultaneously; that stronger correction is the right one when interval coverage is the goal, at the cost of power. Neither procedure rules out a loss of performance above the floor, guarantees promotion, certifies the exploratory rollouts that generate training data, or covers friction values outside \(\mathcal{H}\). A wider training friction grid leaves the test distributions of earlier cells unchanged, and a newly added cell requires an explicit first certification. If the intended claim is limited forgetting rather than a floor, a noninferiority requirement \(p_i(D_t)-p_i(D_{\mathrm{ref}})\ge-\Delta_i\) can be added against a reference \(D_{\mathrm{ref}}\) frozen at the cell's first certification, evaluated on paired fresh resets with a one-sided bound on the mean of the paired indicator differences; freezing the reference keeps small permitted losses from accumulating from one round to the next. The statements hold under the simulated distribution, not on hardware, and for the kept policies evaluated noise-free.

Replay, the PPO clip, and a small learning rate have a precise role here: they raise the chance that the next candidate is accepted. They are not the guarantee. If they fail, the filter rejects the round and no earlier skill is lost in the kept policy; the price is wasted training.

\subsection{What a certificate costs}
Proposition~\ref{prop:retain} says the filter keeps a bad policy only with small probability. A filter that kept nothing would satisfy it too, so the number of episodes must be chosen for \emph{power}, the probability that a good policy passes.

\begin{corollary}[Fewest episodes]\label{cor:cost}
With no failure in \(n\) episodes, \(\underline p=\alpha^{1/n}\) and \(\overline f=1-\alpha^{1/n}\). A cell can be certified at \((\sigma,\phi)\) only if
\begin{equation}
n\ \ge\ n^{\ast}(\sigma,\phi,\alpha)=\left\lceil\frac{\ln(1/\alpha)}{\min\{\ln(1/\sigma),\,-\ln(1-\phi)\}}\right\rceil,
\label{eq:ncost}
\end{equation}
which grows as \(\ln(N/\delta)\) for \(\alpha=\delta/N\).
\end{corollary}
\begin{proof}
With \(m=n\), \(\mathrm{B}^{-1}_{\alpha}(n,1)\) solves \(x^n=\alpha\); with \(\ell_f=0\), \(\mathrm{B}^{-1}_{1-\alpha}(1,n)\) solves \(1-(1-x)^n=1-\alpha\). Any failure lowers \(\underline p\) or raises \(\overline f\), so the failure-free case is the most favourable, and the two conditions rearrange to~\eqref{eq:ncost}.
\end{proof}

\begin{proposition}[Operating characteristic]\label{prop:power}
For cell \(i\) with \(n\) episodes, let \(m_i^{\ast}=\min\{m:\Pr[\mathrm{Bin}(n,\sigma_i)\ge m]\le\alpha\}\) and \(\ell_i^{\ast}=\max\{\ell:\Pr[\mathrm{Bin}(n,\phi_i)\le\ell]\le\alpha\}\). The test~\eqref{eq:accept} passes cell \(i\) if and only if \(m_i\ge m_i^{\ast}\) and \(\ell_{f,i}\le\ell_i^{\ast}\), and a candidate with true probabilities \((p_i,f_i)\) is accepted with probability at least
\begin{equation}
1-\sum_{i\in\mathcal{B}_t}\Big(\Pr\big[\mathrm{Bin}(n,p_i)<m_i^{\ast}\big]+\Pr\big[\mathrm{Bin}(n,f_i)>\ell_i^{\ast}\big]\Big).
\label{eq:power}
\end{equation}
In closed form, with \(\varepsilon_n=\sqrt{\ln(1/\alpha)/(2n)}\), a candidate with \(p_i\ge\sigma_i+2\varepsilon_n\) and \(f_i\le\phi_i-2\varepsilon_n\) in every cell is accepted with probability at least \(1-2|\mathcal{B}_t|\alpha\).
\end{proposition}
\begin{proof}
The Clopper--Pearson lower bound is the smallest success probability not rejected by the exact one-sided binomial test, so \(\underline p_i\ge\sigma_i\) if and only if the test at \(\sigma_i\) rejects, \(\Pr[\mathrm{Bin}(n,\sigma_i)\ge m_i]\le\alpha\), that is, \(m_i\ge m_i^{\ast}\); the fall bound is symmetric. A union bound over the cells gives~\eqref{eq:power}. For the closed form, Hoeffding's inequality shows that every \(x\le\hat p_i-\varepsilon_n\) is rejected at level \(\alpha\), so \(\underline p_i\ge\hat p_i-\varepsilon_n\) and likewise \(\overline f_i\le\hat f_i+\varepsilon_n\); under the stated margins, \(\hat p_i<\sigma_i+\varepsilon_n\) and \(\hat f_i>\phi_i-\varepsilon_n\) each have probability at most \(e^{-2n\varepsilon_n^2}=\alpha\).
\end{proof}

The operating characteristic, not the minimum~\eqref{eq:ncost}, should set \(n\). Take \(\delta=0.05\) and \(N=24\) decisions (one every \(2.5\times10^5\) steps over \(6\times10^6\)), so \(\alpha=\delta/N\approx2.1\times10^{-3}\), and \(\sigma_i=0.90\), \(\phi_i=0.10\). Then \(n^{\ast}=59\), but a test that demands 59 failure-free episodes passes a policy whose true success is \(0.95\) with probability only \(0.95^{59}\approx0.05\); with the Bonferroni level over \(6\times4\) cells and both outcomes, the failure-free requirement is \(n=106\) and the pass probability \(0.95^{106}\approx0.004\). Allowing failures restores power: with \(n=400\) the test of Proposition~\ref{prop:power} accepts up to 23 failures and passes a \(0.95\) policy in one cell with probability \(0.79\). Because every cell must pass, a policy at \(0.95\) in all 24 cells needs about 780 episodes per cell for joint power \(0.8\), a policy at \(0.97\) about 320, and one at \(0.99\) about 150. A certified floor of \(0.90\) is therefore practical only for a policy that is expected to reach about \(0.97\) or more, and the floors \(\sigma_i\) should be set before training, below the expected rate by a margin read from~\eqref{eq:power}.

\subsection{Certified promotion}
When the stage's budget is spent, the last accepted policy is tested on the full set \(\mathcal{I}_k\), including the new cells, which receive their first certification here, and the tier is promoted if and only if
\begin{equation}
\underline p_i\ \ge\ \sigma_i
\quad\text{and}\quad
\overline f_i\ \le\ \phi_i
\qquad\text{for every } i\in\mathcal{I}_k,
\label{eq:gate}
\end{equation}
with the bounds~\eqref{eq:cp} at the level \(\alpha_t\) of that decision, counted in the same budget.

\begin{proposition}[Certified gate]\label{prop:gate}
Under the assumptions of Proposition~\ref{prop:retain}, with probability at least \(1-\delta\), simultaneously, every accepted checkpoint lies in \(\Pi_{k-1}\) and every promoted policy lies in \(\Pi_k\).
\end{proposition}
\begin{proof}
Promotions are decisions with \(\mathcal{B}_t=\mathcal{I}_k\), so they are covered by~\eqref{eq:retain} on the same event.
\end{proof}
Propositions~\ref{prop:identity}--\ref{prop:gate} form one chain: each stage starts feasible, every policy kept during the stage stays feasible for the earlier tiers, a good policy is kept with a probability that the designer controls through \(n\), and the policy handed to the next stage is feasible for all tiers so far. Point-estimate pass rates measured on selection episodes carry no such statement.

\begin{corollary}[Nothing is lost along the ladder]\label{cor:nested}
Because the obligations are cumulative and each cell keeps the thresholds of its first certification, \(\Pi_K\subseteq\Pi_{K-1}\subseteq\cdots\subseteq\Pi_1\) with no condition on the thresholds, and on the event of Proposition~\ref{prop:retain} the final policy satisfies \(p_i(\pi_K^\star)\ge\sigma_i\) and \(f_i(\pi_K^\star)\le\phi_i\) for every cell of every tier.
\end{corollary}
\begin{proof}
\(\mathcal{I}_{j-1}\subseteq\mathcal{I}_j\) and the constraints on \(\mathcal{I}_{j-1}\) are the same in \(\Pi_{j-1}\) and \(\Pi_j\), so \(\Pi_j\subseteq\Pi_{j-1}\). Proposition~\ref{prop:gate} places \(\pi_K^\star\) in \(\Pi_K\).
\end{proof}
A single threshold per tier would not have this property. If tier~1 required standing success \(0.9\) and tier~2 only \(0.7\), a tier-2 policy whose standing success fell to \(0.8\) would meet the tier-2 constraint while violating the standing certificate it had earned; per-cell thresholds fixed at first certification rule this out.

\subsection{A bound on return under a trust region}
A trust region gives a different, weaker kind of retention. Let \(\pi=\pi^{\star}_{k-1}\), let \(A^{\pi}_c\) be its advantage on skill \(c\), \(\varepsilon_A=\max_{z,u}|A^{\pi}_c(z,u)|\), and \(d^{\pi'}_c\) the normalized discounted state distribution of a new policy \(\pi'\).

\begin{proposition}[Return under a trust region]\label{prop:kl}
If \(\mathbb{E}_{z\sim d^{\pi'}_c}\big[\mathrm{KL}\big(\pi'(\cdot\mid z,c)\,\|\,\pi(\cdot\mid z,c)\big)\big]\le\delta_{\mathrm{KL}}\), then
\begin{equation}
J_c(\pi')\ \ge\ J_c(\pi)-\frac{\varepsilon_A\sqrt{2\,\delta_{\mathrm{KL}}}}{1-\gamma}.
\label{eq:klbound}
\end{equation}
\end{proposition}
\begin{proof}
By the performance-difference lemma~\cite{kakade2002approximately}, \(J_c(\pi')-J_c(\pi)=\frac{1}{1-\gamma}\mathbb{E}_{z\sim d^{\pi'}_c}\mathbb{E}_{u\sim\pi'}[A^{\pi}_c(z,u)]\). Since \(\mathbb{E}_{u\sim\pi}[A^{\pi}_c(z,u)]=0\), the inner term is \(\int(\pi'-\pi)A^{\pi}_c\,du\ge-2\varepsilon_A\,\mathrm{TV}(\pi',\pi)\). Pinsker's inequality~\cite{cover2006elements} gives \(\mathrm{TV}\le\sqrt{\mathrm{KL}/2}\), and Jensen's inequality moves the expectation inside the square root.
\end{proof}
The bound concerns return, not the success and fall probabilities that define \(\Pi_{k-1}\), and its state distribution is that of the new policy, which is not known before the update. With \(\gamma\) close to one the factor \(1/(1-\gamma)\) is large, so the bound is loose. We therefore use the acceptance test as the retention mechanism and~\eqref{eq:klbound} only to explain why small, KL-limited updates make acceptance likely.

\section{Learning Process}\label{sec:learn}
Algorithm~\ref{alg:eaa} puts the parts together, and Fig.~\ref{fig:story} shows the ladder it climbs. This part of the paper describes how the method is trained; the constants used in the experiments are given with the setup.

\begin{algorithm}[t]
\caption{Earned-Authority Apprenticeship with acceptance-filtered updates}
\label{alg:eaa}
\begin{algorithmic}[1]
\State Input: tiers \(1..K\), schedules \((g_k,s_k,D_k)\), band~\eqref{eq:band}, per-cell certificates \((\sigma_i,\phi_i)\), decision levels \(\alpha_t\) with \(\sum_t\alpha_t\le\delta\)
\State Initialize at the prior: residual zero, \(\theta^{\mathrm{acc}}\gets\theta_0\)
\For{tier \(k=1\) to \(K\)}
  \State Insert identity blocks; carry the normalizer; re-warm the critic \Comment{Prop.~\ref{prop:identity}}
  \State Propose \((g_k,s_k)\) as the first candidate; accept it only if~\eqref{eq:accept} holds
  \While{stage budget remains and the observer has not stopped}
    \State Coach draws tasks by~\eqref{eq:coach}, replaying \(\mathcal{C}_{<k}\) with probability \(\rho\)
    \State Run PPO from \(\theta^{\mathrm{acc}}\) for one round; pick candidate \(\theta'\) by \(S\)~\eqref{eq:score}
    \If{\(\theta'\) passes~\eqref{eq:accept} on fresh episodes of \(\mathcal{C}_{<k}\times\mathcal{H}\)}
      \State \(\theta^{\mathrm{acc}}\gets\theta'\) \Comment{Prop.~\ref{prop:retain}}
    \EndIf
  \EndWhile
  \If{\(\pi_{\theta^{\mathrm{acc}}}\) passes~\eqref{eq:gate} on fresh episodes of \(\mathcal{C}_{\le k}\times\mathcal{H}\)}
    \State \(\pi_k^\star\gets\pi_{\theta^{\mathrm{acc}}}\) \Comment{Prop.~\ref{prop:gate}}
  \Else
    \State Retry from \(\pi^\star_{k-1}\) at half the learning rate (at most three attempts), then stop for review
  \EndIf
\EndFor
\State \Return \(\pi_K^\star\)
\end{algorithmic}
\end{algorithm}

\subsection{Frontier coach with tier replay}
At tier \(k\) the coach draws a skill from \(\mathcal{C}_k\) with probability \(1-\rho\) and from \(\mathcal{C}_{<k}\) with probability \(\rho\), which realizes \(\nu_k\) in~\eqref{eq:stage}. For the drawn skill, the difficulty \(\xi\) is binned, and each bin keeps an exponential moving estimate \(\hat c_b\) of training success. Bins are drawn with weight
\begin{equation}
w_b\ \propto\ \hat c_b(1-\hat c_b)+\epsilon,
\label{eq:coach}
\end{equation}
which peaks where the learner succeeds about half the time, the competence frontier~\cite{weng2020curriculum}. The weight has a direct reading. For a binary outcome \(R\in\{0,1\}\) with success probability \(c\) and the baseline \(c\), the score-function gradient of the success probability is \(\mathbb{E}[(R-c)\nabla\log\pi]\), and the outcome's variance \(\mathbb{E}[(R-c)^2]=c(1-c)\) scales the signal it carries. Bins that the learner always or never solves have \(c(1-c)\to0\) and teach nothing about success; the floor \(\epsilon\) keeps them in the replay. Friction \(\eta\) is drawn from a grid \(\mathcal{H}\) that widens from nominal to the full sweep as \(k\) grows. At the last tier the coach also builds chains, such as turn then reach then turn.

\subsection{Authority, scaffold, and capacity schedule}
\begin{figure*}[t]
\centering
\begin{tikzpicture}[x=1cm, y=1cm, font=\scriptsize]
\def\bx{3.0}\def\bs{3.45}\def\yb{1.15}
\def\tW{1.38}\def\tH{1.035}\def\tG{0.05}
\def\tierx#1{0.5+#1*\bs}
\foreach \i/\h in {0/1.75, 1/2.1, 2/2.45, 3/2.8}{
  \node[eaa box=eaaDark, minimum width=\bx cm, minimum height=\h cm] (t\i) at ({\tierx{\i}},\yb) {};
}
\node[eaa box=eaaDark, dash pattern=on 2.2pt off 1.3pt, fill=eaaMid!10, minimum width=\bx cm, minimum height=3.15cm]
  (t4) at ({\tierx{4}},\yb) {};
\node[eaa title=eaaDark] at ([shift={(0.1,-0.08)}]t0.north west) {Tier 0: The manual};
\node[eaa title=eaaDark] at ([shift={(0.1,-0.08)}]t1.north west) {Tier 1: Entry};
\node[eaa title=eaaDark] at ([shift={(0.1,-0.08)}]t2.north west) {Tier 2: Amateur};
\node[eaa title=eaaDark] at ([shift={(0.1,-0.08)}]t3.north west) {Tier 3: Pro};
\node[eaa title=eaaDark] at ([shift={(0.1,-0.08)}]t4.north west) {Tier 4: Master$^\dagger$};
\node[eaa small, anchor=north west] at ([shift={(0.1,-0.38)}]t0.north west)
  {rules hand-coded, no learning\\[0.5pt] servo $\cdot$ heading pulse\\[0.5pt] stance map $\cdot$ lean band};
\pic at ({\tierx{0}+0.12},{\yb+0.25}) {eaa servo};
\pic at ({\tierx{0}+1.05},{\yb+0.14}) {eaa pulse};
\pic at ({\tierx{0}+2.0},{\yb+0.25}) {eaa band};
\node[eaa tile, anchor=south west] (s) at ({\tierx{1}+0.22+0*1.33},{\yb+0.08})
  {\includegraphics[height=1.58cm]{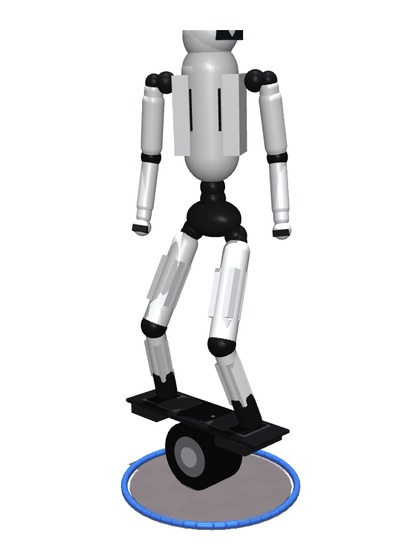}};
\node[eaa tag] at ([yshift=1pt]s.south) {Stand};
\node[eaa tile, anchor=south west] (s) at ({\tierx{1}+0.22+1*1.33},{\yb+0.08})
  {\includegraphics[height=1.58cm]{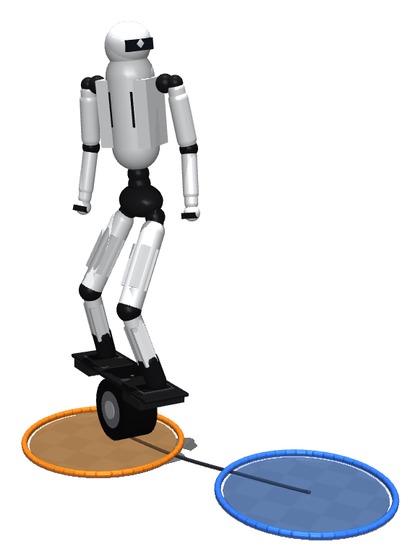}};
\node[eaa tag] at ([yshift=1pt]s.south) {Shuttle};
\node[eaa tile, anchor=south west] (s) at ({\tierx{2}+0.06+0*(\tW+\tG)},{\yb+0.06+1*(\tH+\tG)})
  {\includegraphics[width=\tW cm]{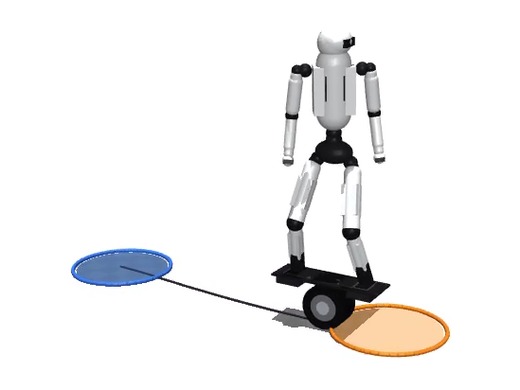}};
\node[eaa tag] at ([yshift=1pt]s.south) {Reach};
\node[eaa tile, anchor=south west] (s) at ({\tierx{2}+0.06+1*(\tW+\tG)},{\yb+0.06+1*(\tH+\tG)})
  {\includegraphics[width=\tW cm]{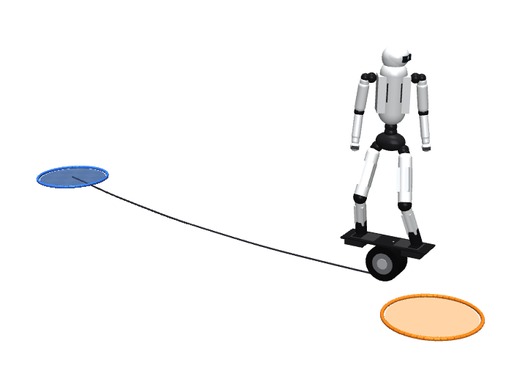}};
\node[eaa tag] at ([yshift=1pt]s.south) {Sprint};
\node[eaa tile, anchor=south west] (s) at ({\tierx{2}+0.06+0.5*(\tW+\tG)},{\yb+0.06+0*(\tH+\tG)})
  {\includegraphics[width=\tW cm]{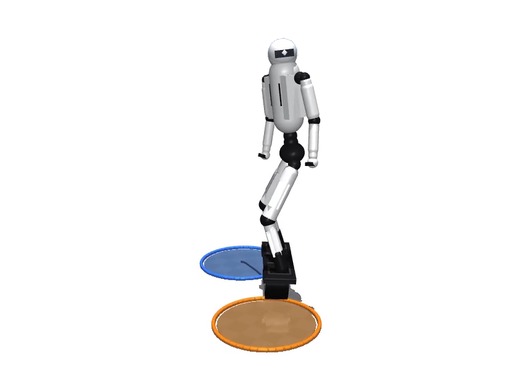}};
\node[eaa tag] at ([yshift=1pt]s.south) {Turn};
\node[eaa tile, anchor=north west] (s) at ({\tierx{3}+0.06+0*(\tW+\tG)},{\yb+2.8-0.36})
  {\includegraphics[width=\tW cm]{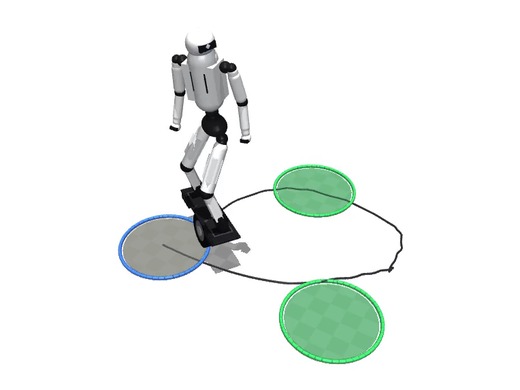}};
\node[eaa tag] at ([yshift=1pt]s.south) {Polygon};
\node[eaa tile, anchor=north west] (s) at ({\tierx{3}+0.06+1*(\tW+\tG)},{\yb+2.8-0.36})
  {\includegraphics[width=\tW cm]{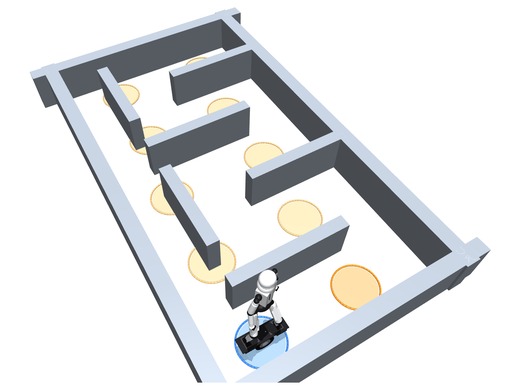}};
\node[eaa tag] at ([yshift=1pt]s.south) {Maze$^\dagger$};
\foreach \n [count=\j from 0] in {{Slalom $+$\\friction shifts$^\dagger$}, {chained\\skills$^\dagger$}}{
  \node[draw=eaaDark, dash pattern=on 1.8pt off 1.1pt, rounded corners=1.2pt, fill=white,
        minimum width=\tW cm, minimum height=\tH cm, inner sep=0pt, anchor=north west, align=center,
        font=\fontsize{6.5}{7.6}\selectfont, text=eaaDark]
    at ({\tierx{3}+0.06+\j*(\tW+\tG)},{\yb+2.8-0.36-\tH-\tG}) {\n};
}
\node[eaa tile, draw=eaaDark, anchor=north] (m) at ({\tierx{4}+\bx/2},{\yb+3.15-0.34})
  {\includegraphics[height=1.8cm, trim=20 30 20 50, clip]{fig/eaa/sim-pose-pro.jpg}};
\node[eaa note, anchor=south east, fill=white, fill opacity=0.88, text opacity=1, font=\fontsize{6}{7}\itshape]
  at ([shift={(-1pt,1pt)}]m.south east) {target pose};
\node[eaa txt, anchor=north, align=center] at ([yshift=-0.05cm]m.south)
  {ride-and-reach with arms\\[0.5pt] stunt maneuvers\\[0.5pt] push recovery};
\foreach \i/\g/\s/\nb in {0/0/1.0/0, 1/0.4/1.0/1, 2/0.7/0.7/2, 3/1.0/0.4/4, 4/1.0/0.25/8}{
  \node[draw=eaaDark, line width=0.9pt, rounded corners=1.5pt, fill=white, minimum width=\bx cm,
        minimum height=0.92cm, inner sep=0pt, anchor=south west] (p\i) at ({\tierx{\i}},0) {};
  \fill[eaaDark!10] ({\tierx{\i}+2.3},0.68) rectangle ++(0.58,0.08);
  \fill[eaaDark!10] ({\tierx{\i}+2.3},0.42) rectangle ++(0.58,0.08);
  \fill[eaaMid] ({\tierx{\i}+2.3},0.68) rectangle ++({0.58*\g},0.08);
  \fill[eaaDark] ({\tierx{\i}+2.3},0.42) rectangle ++({0.58*\s},0.08);
  \node[eaa small, anchor=west] at ({\tierx{\i}+0.1},0.72) {authority $g=\g$};
  \node[eaa small, anchor=west] at ({\tierx{\i}+0.1},0.46) {prior weight $s=\s$};
  \node[eaa small, anchor=west] at ({\tierx{\i}+0.1},0.18) {blocks $D=\nb$};
  \ifnum\nb>0
    \foreach \b in {1,...,\nb}{
      \draw[eaaDark, fill=eaaLight, line width=0.4pt]
        ({\tierx{\i}+1.55+0.13*(\b-1)},0.12) rectangle ++(0.09,0.09);
    }
  \fi
}
\foreach \i/\j in {0/1,1/2,2/3,3/4}{
  \draw[eaa arrow] (p\i.east) -- (p\j.west)
    node[midway, diamond, draw=eaaDark, fill=eaaLight, line width=0.9pt, inner sep=0.25pt,
         font=\fontsize{6.5}{7}\selectfont, text=eaaDark] {$G_\i$};
}
\node[eaa txt, rotate=90, align=center] at (0.18,0.46) {earned\\authority};
\draw[eaa arrow, line width=1.45pt] ({\tierx{0}},4.55) -- ({\tierx{4}+\bx},4.55);
\node[eaa txt, anchor=north west] at ({\tierx{0}},4.42) {more demanding tasks, less scaffolding, more capacity};
\end{tikzpicture}
\caption{The skill ladder. Each tier adds skills and, after its gate $G_k$ passes, enlarges the residual's authority $g_k$, fades the prior's weight $s_k$, and adds residual blocks $D_k$. Entries marked $^\dagger$ were not trained as ladder stages in this paper; the maze is used in the navigation benchmark. The $(g_k,s_k,D_k)$ values are design choices, not tuned. Thumbnails are MuJoCo frames in the sideways stance, with the maze at reset; the tier-4 image is the MuJoCo render of the pro target pose used in the posture phase.}
\label{fig:story}
\end{figure*}

In~\eqref{eq:band}, the authority \(g_k\) grows with the tier: early exploration is confined to a narrow band, and the full band is granted only after the lower gates pass. The prior weight \(s_k\) falls with the tier, so the policy gradually owns the speed, heading, and twist-synchronized lean commands. The stance controller is never faded, because it holds the body over the axle. The depth \(D_k\) grows at promotion by Proposition~\ref{prop:identity}; insertion keeps the policy but not the optimization, so the critic is re-warmed with the actor frozen after each insertion. Even with the network unchanged, moving the schedule from \((g_{k-1},s_{k-1})\) to \((g_k,s_k)\) perturbs the commanded speed by at most
\begin{equation}
\lvert\Delta v_{\mathrm{cmd}}\rvert\ \le\ \lvert s_k-s_{k-1}\rvert\,\bar v_{\mathrm{servo}}+\beta_v\lvert g_k-g_{k-1}\rvert ,
\label{eq:schedstep}
\end{equation}
with \(\bar v_{\mathrm{servo}}=0.4\)\,m/s the servo clip, so small schedule steps keep the first candidate of a tier close to the certified policy and make its acceptance likely. The schedule in Fig.~\ref{fig:story} is a design choice, not tuned.

\subsection{Reward}
The reward of skill \(c\) is
\begin{equation}
\begin{aligned}
r_c ={}& w_d(d^{-}-d)+w_e(e^{-}-e)+w_s(\hat{s}^{-}-\hat{s})\\
&-c_{\mathrm{speed}}-c_{\mathrm{over}}-c_{\mathrm{ring}}-c_{\mathrm{time}}-w_\xi\,\bar\xi\\
&+R_{\mathrm{arr}}\mathbf{1}_{\mathrm{arrive}}-R_{\mathrm{fall}}\mathbf{1}_{F}\\
&+\big(R_{\mathrm{done}}+R_{\mathrm{fast}}(1-t/T)\big)\mathbf{1}_{\mathrm{done}},
\end{aligned}
\label{eq:reward}
\end{equation}
where \(d\) is the distance to the target, \(e\) the heading error, \(\hat s\) the distance from the target to the stopping point predicted by the identified stopping model~\eqref{eq:stop}, and \(\bar\xi\in[0,1]\) a shake measure of jerk, yaw acceleration, and body rocking. Near a stop, \(c_{\mathrm{speed}}\) penalizes closing faster than a braking profile and \(c_{\mathrm{over}}\) penalizes passing the target; \(c_{\mathrm{ring}}\) penalizes motion inside the ring and \(c_{\mathrm{time}}\) is a time cost. The first three terms are potential differences, but they are not discounted and \(\hat s\) depends on the model, so the policy-invariance result of~\cite{ng1999policy} does not apply. Every shaping term is bounded so that no run of penalties makes a fall the cheaper outcome, except where noted with the experiments. The reward shapes learning only; feasibility is defined by the predicates in~\eqref{eq:pf}, not by the return.

\subsection{Selection, transfer, and the observer}
Within a round, checkpoints are ranked on noise-free selection episodes by
\begin{equation}
S=\bar{\sigma}-w_f\,\bar{f}-w_o\,\bar{o}-w_t\,\bar{t}-w_{\xi}'\,\bar{\xi},
\label{eq:score}
\end{equation}
with success rate \(\bar\sigma\), fall rate \(\bar f\), mean overshoot \(\bar o\), mean finish time \(\bar t\), and mean shake \(\bar\xi\). Ranking only proposes a candidate; acceptance~\eqref{eq:accept} and promotion~\eqref{eq:gate} use fresh episodes. The next tier starts from the weights of the promoted policy, \(\pi_{k+1}^{(0)}=\pi_k^{\star}\), with the observation normalizer carried over. An observer reads the training log at a fixed cadence and stops an attempt if exploration noise, the approximate KL divergence, the training fall rate, or the evaluation score leave preset ranges; a stopped attempt retries from the same initial weights with a smaller learning rate, KL limit, and exploration scale.

\subsection{Earned posture authority}
Posture is an authority over the stance reference rather than over the commands. Let \(q_0\) be the basic crouch and \(q_{\mathrm{pro}}\) a target pose with the soles on the pads. A level \(b\in\{0,\Delta b,\ldots,1\}\) sets
\begin{equation}
q_{\mathrm{ref}}(b)=q_0+b\,(q_{\mathrm{pro}}-q_0)
\label{eq:posture}
\end{equation}
in \(\tau_{\mathrm{pd}}\) of~\eqref{eq:band}, and a bounded pose term \(w_q\,b\,\exp\!\big(-\lVert W(q-q_{\mathrm{pro}})\rVert^2/\varsigma^2\big)\) is added to~\eqref{eq:reward}. The observation's joint offsets are taken from the current reference, so a trained rider can be loaded at any level. The level is earned: after a window of training episodes at the current level it rises by \(\Delta b\) if the window's success is at least \(\sigma_{\uparrow}\) and its fall rate at most \(\phi_{\uparrow}\), and falls back by \(\Delta b\) if success is at most \(\sigma_{\downarrow}\) or the fall rate at least \(\phi_{\downarrow}\). A fraction \(\rho_b\) of episodes replays a random lower level down to \(b=0\) and does not count toward the window. Read against~\eqref{eq:stage}, riding in the basic crouch is the earlier skill and riding at level \(b\) the new one. A kept checkpoint must pass at its level and at \(b=0\), which is the acceptance test~\eqref{eq:accept} with the basic crouch as the old cell, implemented here with point estimates rather than Clopper--Pearson bounds.

A contrastive critic~\cite{eysenbach2022contrastive}, for which depth scaling has been reported~\cite{wang2025thousand}, can replace the value function of PPO in this process. It is not trained in this paper and plays no part in the propositions.

\section{Experiments and Validation}\label{sec:exp}
\subsection{Simulated plant}
The rider is a 29-degree-of-freedom humanoid of about 42\,kg in MuJoCo~\cite{todorov2012mujoco}, with both soles welded to the deck. The weld removes sole slip from the plant; it is a simulator assumption, not a measured grip. A hub loop holds the deck level, and the policy never commands it. Only the deck frame and the tire collide with obstacles. The deck is about 0.68\,m long and 0.24\,m wide.

Leaning moves the center of mass ahead of the axle, and the hub loop accelerates to restore it. Lean replaces the lead-screw shift of the unaugmented wheel~\cite{harwani2026event}. The identified stopping distance from speed \(v\), fit in the same simulator, is
\begin{equation}
s = |v|\,T_{\mathrm{lag}} + \frac{v^{2}}{2 a_{\mathrm{b}}},\qquad T_{\mathrm{lag}}=0.5\,\mathrm{s},\ a_{\mathrm{b}}=0.12\,\mathrm{m/s^2}.
\label{eq:stop}
\end{equation}
At \(0.4\)\,m/s the wheel needs about \(0.87\)\,m to stop. The same model is used for both stances. The sideways lean interval is narrower, so a lean-limited brake need not match~\eqref{eq:stop} there, and we do not claim it does.

Yaw follows the friction-gated model of~\cite{harwani2026event}. A turn is a hip pulse of period \(0.8\)\,s that rises in \(0.08\)\,s and returns slowly, with amplitude \(A_\psi=1\)\,rad on the waist yaw at a unit command. The fast rise exceeds tire breakaway, which is \(0.117\)\,N\(\cdot\)m on the unloaded wheel and about \(0.5\)\,N\(\cdot\)m under the rider; the body yaw inertia is \(0.28\)\,kg\(\cdot\)m\(^2\). The slow return stays below breakaway. Over \(5\)\,s, the twist alone turns the loaded wheel about \(15^\circ\) and the twist with synchronized lean about \(70^\circ\). The resulting yaw rate, about \(0.25\)--\(0.3\)\,rad/s, limits how tight a corner the rider can take while rolling.

\subsection{Prior, stances, and the instruction map}
The policy runs at \(25\)\,Hz and outputs \(u\in[-1,1]^{32}\). In~\eqref{eq:band}, \(\beta_v=0.8\)\,m/s, \(k_e=1.5\), \(\beta_\psi=0.6\), \(\beta_\lambda=0.08\)\,rad, and \(\beta_\tau=0.05\). The speed servo \(v_{\mathrm{servo}}\) is a go-to-target law with \(1.5\)\,s lookahead, clipped to \(\pm0.4\)\,m/s before the residual is added. In~\eqref{eq:shield}, \(k_\ell=0.28\)\,rad\,s/m and the low-pass has a \(0.2\)\,s time constant. The stance controller runs at \(100\)\,Hz. Table~\ref{tab:impl} lists how each instruction of Table~\ref{tab:manual} is implemented. Because \(v_{\mathrm{cmd}}\) can exceed the servo's \(\pm0.4\)\,m/s,~\eqref{eq:stop} gives about \(0.87\)\,m at \(0.4\)\,m/s and about \(6.6\)\,m at \(1.2\)\,m/s, which is why the shield does not bound the stopping distance.

In the \emph{forward} stance the feet point along travel, \(\ell_{\mathrm{eq}}=-0.138\)\,rad, and \([\ell_{\mathrm{lo}},\ell_{\mathrm{hi}}]=[-0.21,-0.04]\)\,rad. In the \emph{sideways} stance the feet lie across the deck, the trunk faces the wheel's right, and the head faces travel; \(\ell_{\mathrm{eq}}=0\), the interval is \([-0.07,0.07]\)\,rad, and the stance adds a foot-fixed sag gain of \(8\), a lateral trim gain of \(1.4\), and roll feedback of \(-0.3\) on angle and \(-0.12\) on rate. A stance comparison therefore compares posture and gains together.

\begin{table}[t]
\caption{Implementation of each instruction in the experiments.}
\label{tab:impl}
\centering
\footnotesize
\setlength{\tabcolsep}{4pt}
\begin{tabular}{>{\raggedright\arraybackslash}p{0.34\columnwidth}>{\raggedright\arraybackslash}p{0.58\columnwidth}}
\toprule
Instruction & Implementation \\
\midrule
Lean forward to go, back to brake & speed servo \(v_{\mathrm{servo}}\), clipped to \(\pm0.4\)\,m/s, realized as lean in the stance interval \\
Twist the hips toward the turn & heading pulse \(u_\psi=\mathrm{clip}(-1.5e)\), \(q_{\mathrm{yaw}}=u_\psi p_t\) \\
Lean into the twist & lateral lean \(0.08\,s_\pm|u_\psi|p_t\), synced to the pulse \\
Brake early; the board answers late & stop preview from~\eqref{eq:stop} \\
Knees bent, weight over the wheel & stance controller \(\tau_{\mathrm{pd}}\): crouch, center of mass over the axle \\
Don't lean past your stance & lean target clipped to the stance interval (Prop.~\ref{prop:lean}) \\
Don't ride faster than you can stop & servo clipped to \(\pm0.4\)\,m/s; closing-speed reference near a stop; the residual is not clipped \\
Don't tip over & pitch \(>0.75\)\,rad, roll \(>0.60\)\,rad, or torso \(<0.45\)\,m ends the episode \\
Don't attempt a harder skill first & certificate on earlier skills, \eqref{eq:accept} and~\eqref{eq:gate} \\
\bottomrule
\end{tabular}
\end{table}

\subsection{Tasks, observation, reward, and training}
Skills are grouped into tiers: \(\mathcal{C}_1\) (stand, shuttle), \(\mathcal{C}_2\) (reach, sprint, turn), and \(\mathcal{C}_3\) (polygon), with the prior alone forming tier~0. The friction scale \(\eta\) multiplies every MuJoCo friction coefficient and is drawn once per episode~\cite{tobin2017domain}; with welded soles it changes tire friction only. The observation \(z\) has 111 scalars: the target and next target in the deck frame (clipped to \(\pm6\)\,m), \(\sin e\) and \(\cos e\), deck pitch, roll, their rates, speed, and yaw rate, the center-of-mass error and velocity in the deck frame, 29 joint offsets from the crouch reference, 29 scaled joint velocities, the previous action, hold progress, remaining mission fraction, and the pulse phase. The reported runs train one policy per stage, so no skill token is needed. The goal predicate \(G_c\) requires a \(2\)\,s hold inside a \(0.35\)\,m ring at \(|v|<0.08\)\,m/s, with filtered acceleration below \(0.2\)\,m/s\(^2\) and pitch rate below \(0.5\)\,rad/s; polygon corners count when passed within \(0.5\)\,m. The failure predicate \(F\) is pitch beyond \(0.75\)\,rad, roll beyond \(0.60\)\,rad, or torso height below \(0.45\)\,m.

In~\eqref{eq:reward}, \(w_d=10\), \(w_e=2\), \(w_s=5\), \(w_\xi=0.02\), \(R_{\mathrm{arr}}=10\), \(R_{\mathrm{done}}=10\), \(R_{\mathrm{fast}}=15\), and \(R_{\mathrm{fall}}=30\). Inside \(1.5\)\,m of a stop, \(c_{\mathrm{speed}}\) penalizes closing faster than \(\sqrt{2a_{\mathrm b}\max(d-0.1,\,0)}+0.08\), which uses the brake term and omits the lag. The time cost \(c_{\mathrm{time}}=0.5\,\Delta t\) applies to sprint, turn, and polygon; over a \(60\)\,s polygon it sums to \(30\), the size of the fall penalty, so a fall is not strictly the worst return on that horizon. The \(\hat s\) potential is unbounded in speed in the riding runs, which mattered once the wheel could run away.

Stages run in order (Table~\ref{tab:stages}): stand, shuttle (out and back), reach (a ring \(1.5\)--\(2.5\)\,m ahead), sprint (up to \(5\)\,m), turn (a ring off the heading line), and polygon (a triangle or square with a stop at the last corner). We use PPO~\cite{schulman2017proximal} in Stable-Baselines3~\cite{raffin2021stable} with clip \(0.2\), GAE \(\lambda=0.95\), \(\gamma=0.995\), \(1024\) steps per environment, minibatches of \(512\), \(10\) epochs, learning rate \(10^{-4}\), entropy coefficient \(0\), gradient norm \(0.5\), and two hidden layers of \(256\) units for the actor and the critic. When the approximate KL exceeds \(0.02\), Stable-Baselines3 stops the remaining epochs of that update without restoring earlier weights. Exploration starts at a standard deviation of \(0.3\) on speed and turn, \(0.15\) on lateral lean, and \(0.1\) on the joints. In~\eqref{eq:score}, \(w_f=0.5\), \(w_o=0.05\)\,m\(^{-1}\), \(w_t=0.005\)\,s\(^{-1}\) (a missing time entered as \(60\)\,s), and \(w_\xi'=0.2\), on 10 selection episodes. The observer reads a row every \(20\,000\) steps; after \(150\,000\) steps it stops an attempt if the exploration standard deviation exceeds \(1\), if the approximate KL exceeds \(0.15\) on three consecutive rows, if the training fall rate exceeds the run's early rate by \(0.35\) on three rows, or if two consecutive evaluations score \(0.3\) below the start of the attempt. A stopped attempt retries at half the learning rate and at \(0.7\) times the KL limit and exploration scale.

\begin{table}[t]
\caption{Horizon and the point-estimate success rate required before transfer in the staged special case.}
\label{tab:stages}
\centering
\begin{tabular}{llcc}
\toprule
Tier & Stage & Horizon (s) & Pass rate \\
\midrule
1 & Stand   & 8  & 0.90 \\
1 & Shuttle & 18 & 0.70 \\
2 & Reach   & 20 & 0.70 \\
2 & Sprint  & 24 & 0.70 \\
2 & Turn    & 25 & 0.50 \\
3 & Polygon & 60 & 0.40 \\
\bottomrule
\end{tabular}
\end{table}

\subsection{What the reported runs implement}
The riding runs are the fixed special case of the method: \(g_k\equiv1\), \(s_k\equiv1\), a fixed two-layer network, uniform task sampling, no replay, one policy per stage started from the previous stage's best checkpoint, and the point-estimate pass rates of Table~\ref{tab:stages} in place of~\eqref{eq:gate}. The posture runs add one earned authority with back-off, replay of lower levels, and a two-level point-estimate checkpoint test at the current level and at the basic crouch. The acceptance-filtered update~\eqref{eq:accept}, the certified gate~\eqref{eq:gate}, the coach~\eqref{eq:coach}, and depth growth were not run; Propositions~\ref{prop:retain} and~\ref{prop:gate} therefore describe the method, not the reported numbers. In the riding runs the observer never fired, so those runs do not test it. All results are noise-free policy evaluations in MuJoCo on one training seed per stance, and intervals are Wilson 95\% intervals over episodes, not over seeds.

\subsection{Riding: turns, polygons, and friction}
Table~\ref{tab:ride} reports the evaluation that selected each checkpoint. It is not a held-out test, which is why a noise-free success of \(1.00\) can sit next to a sweep rate of \(0.87\) at friction scale \(1.0\). The friction sweep uses 30 episodes at each scale \(0.6,0.8,1.0,1.2\).

\begin{table}[t]
\caption{Turn and polygon results on the checkpoint-selection episodes (10 per row). Time is the mean finish time on successes; shake is in \([0,1]\). Prior-only times were not logged.}
\label{tab:ride}
\centering
\begin{tabular}{lccc}
\toprule
Condition & Success & Time (s) & Shake \\
\midrule
Forward prior, turn & 0.00 & -- & -- \\
Sideways prior, turn & 0.90 & -- & -- \\
Forward trained, turn & 1.00 & 12.2 & 0.37 \\
Sideways trained, turn & 1.00 & 10.5 & 0.37 \\
No prior (residual only), turn & 0.70 & 17.4 & 0.69 \\
Forward trained, polygon & 1.00 & 41.3 & 0.57 \\
Sideways trained, polygon & 1.00 & 29.6 & 0.54 \\
\bottomrule
\end{tabular}
\end{table}

\begin{figure*}[t]
\centering
\includegraphics[width=\textwidth]{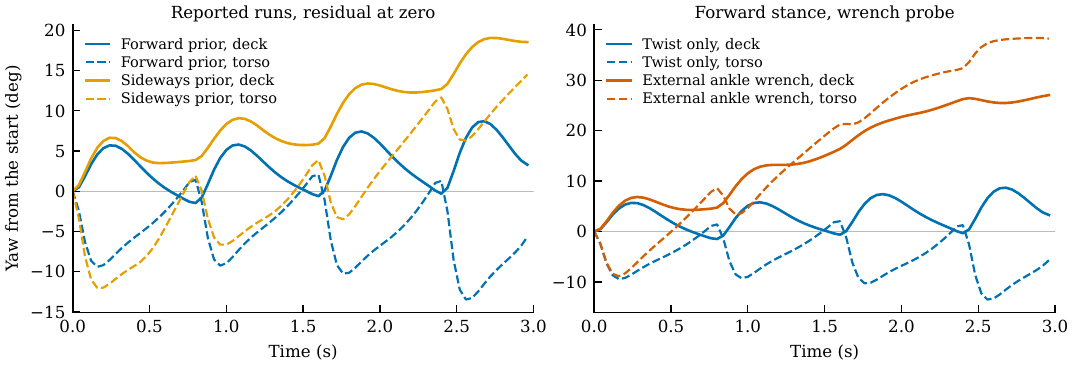}\\[2pt]
\includegraphics[width=\textwidth]{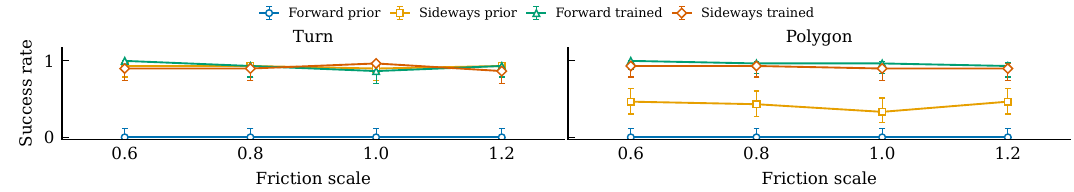}
\caption{Top: zero-residual yaw over 3\,s, unwrapped from the start; solid lines are deck yaw and dashed lines torso yaw. Left is the plant used in all runs; right adds an external ankle wrench used only as a probe. Bottom: success on 30 episodes at each friction scale with Wilson 95\% intervals. The forward prior completes no turn and no polygon.}
\label{fig:ride}
\end{figure*}

The prior alone is not enough; practice on top of it is. With zero residual, the forward deck yaws \(+3.3^\circ\) in 3\,s while the torso yaws \(-5.7^\circ\) (Fig.~\ref{fig:ride}). The twist mostly exchanges momentum with the torso while tire friction holds the deck. The sideways deck yaws \(+18.5^\circ\) and the torso \(+14.5^\circ\) in the same time, and the sideways prior already succeeds on \(0.90\) of its turn episodes. Training the forward residual raises turn success from \(0\) to \(1.00\) and polygon success to \(1.00\). We have no torque trace of that policy, so the mechanism of the learned yaw is not identified. Across the friction sweep, trained turn success is at least \(0.87\) and polygon success at least \(0.90\) for both stances. Neighboring sweep rates overlap once intervals are drawn; what remains separated is the forward prior at zero against every other condition, and the polygon finish times. The sideways rider finishes the polygon in \(29.6\)\,s against \(41.3\)\,s for the forward rider. Because the sideways map has extra gains, we do not attribute this gap to posture alone.

\begin{figure*}[t]
\centering
\includegraphics[width=\textwidth]{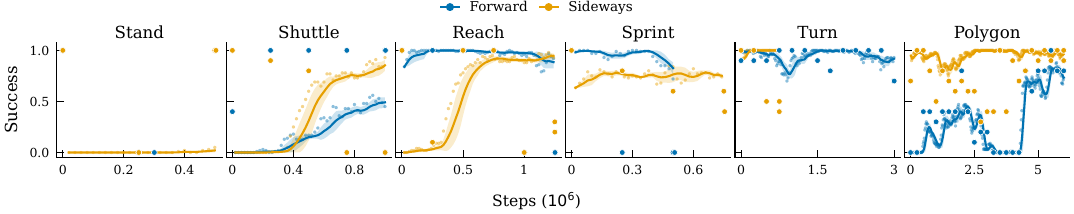}
\caption{Training success on each stage, one seed. Faint dots: the exploration-on log every $20\,000$ steps; line and band: rolling mean and standard deviation. Solid dots: a noise-free evaluation of 10 episodes. Forward stand kept no training log.}
\label{fig:train}
\end{figure*}

Fig.~\ref{fig:train} is the training log. On the sideways run, stand, shuttle, and sprint kept their best score at the transferred checkpoint. Turn placed its best at \(2.5\!\cdot\!10^{5}\) steps and polygon at \(4.75\!\cdot\!10^{6}\); the forward turn and polygon placed theirs at \(2.75\!\cdot\!10^{6}\) and \(5.5\!\cdot\!10^{6}\). The forward turn overshoots by \(0.015\)\,m and the forward polygon by \(0.13\)\,m; sideways overshoot was not logged. These step counts are not a curriculum ablation, since turn and polygon were never trained from the prior with early stages removed.

Practice without the prior is possible but worse. The no-prior turn policy was trained with the speed and heading servos removed, not through the staged pipeline. It reaches success \(0.70\) in \(17.4\)\,s with shake \(0.69\) and fall rate \(0.1\). The turn pass rate would transfer it (\(0.70>0.50\)) while \(S\) ranks it below the full prior. These do not conflict, but the comparison does not separate the band from the staging, and the baseline had no separate tuning budget.

\begin{figure}[t]
\centering
\includegraphics[width=\columnwidth]{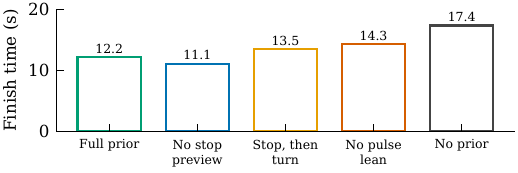}
\caption{Mean finish time on successful forward-turn evaluations with one prior term removed (one seed).}
\label{fig:ablation}
\end{figure}

Fig.~\ref{fig:ablation} removes one prior term at a time on the forward turn, which tests the sign instructions one by one. The synchronized side lean matters most: without it, friction-sweep success falls to \(0.80\) and the finish time rises from \(12.2\) to \(14.3\)\,s. Forcing a stop before each heading change finishes in \(13.5\)\,s with sweep success \(0.93\) (per-scale counts were not retained). Dropping the stop preview finishes in \(11.1\)\,s at success \(1.00\), faster than the full prior, so the preview does not help on a turn that asks for no long hold. Whether it matters on the polygon was not tested.

\subsection{Navigation layer for deployment}
The trained rider tracks a target it can see. For deployment in cluttered scenes, a navigation layer decides where that target is and how fast the rider may approach it (Fig.~\ref{fig:system}, top). It is added to a trained rider without changing its weights. Obstacles \(\mathcal{O}\) are circles (trees, people) and oriented boxes (walls, benches, planters), and \(\mathrm{sd}(x)\) is the signed distance from a point to the nearest one.

The planner inflates obstacles by \(R=0.30\)\,m, about the radius the deck sweeps when it turns in place. It runs 8-connected A*~\cite{hart1968astar} on a \(0.05\)\,m grid through the mission waypoints in order. Each cell costs \(1+6\,\mathrm{clip}\big((R+0.45-\mathrm{sd})/0.45,0,1\big)^2\), so the path keeps to the middle of passages narrower than \(0.9\)\,m beyond the inflation. Laplacian smoothing then rounds the corners and rejects any move that brings a point within \(R+0.02\)\,m of an obstacle. Planning takes about \(30\)\,ms per scene. Along the arc length \(s\) of the path,
\begin{equation}
v_{\mathrm{ref}}(s)=\min\!\Big(0.4,\ \frac{\omega_{\max}}{\kappa(s)},\ 0.14+0.8\,\big(\mathrm{sd}(s)-R\big)\Big),
\label{eq:profile}
\end{equation}
with yaw-rate limit \(\omega_{\max}=0.3\)\,rad/s, curvature \(\kappa\) measured over \(0.6\)\,m, and a floor of \(0.14\)\,m/s, below which the rider barely tracks speed. A backward pass enforces braking at \(0.08\)\,m/s\(^2\), below the measured \(a_{\mathrm b}\), and the profile ends at zero at the goal. Because the lean acts about \(T_{\mathrm{lag}}\) late, the servo reads the profile at \(s+0.3+|v|T_{\mathrm{lag}}\).

The rider's target is the path point \(L(s)=0.45+0.30\,\mathrm{clip}\big((\mathrm{sd}(s)-R)/0.4,0,1\big)\) metres ahead. The short lookahead in tight places makes the deck enter gaps aligned. The commanded speed is \(v_{\mathrm{ref}}\) times the gate \(\mathrm{clip}\big((0.75-|e|)/0.45,\,0,1\big)\). When the target is more than \(0.75\)\,rad off the nose, the rider stops and the twist pulse turns it in place, the only way through a corridor narrower than its carving radius. On the final segment the target is the goal, and the go-to-target servo and ring-hold arrival used in training apply unchanged.

The deck is modelled as a capsule through its nose, center, and tail points \(x_j\), \(j\in\{1,2,3\}\), with half-length \(0.30\)\,m and radius \(0.13\)\,m. Let \(h_j=\mathrm{sd}(x_j)-0.13\) be the clearance of each point, \(n_j=\nabla\mathrm{sd}(x_j)\) its outward normal, and \(\ell_j\in\{0.30,0,-0.30\}\)\,m its signed offset along the heading \(\hat t\). With signed speed \(v\) and yaw rate \(\omega\), point \(j\) moves with velocity \(v\hat t+\ell_j\omega\hat t^{\perp}\), and the kinematic barrier condition with a class-\(\mathcal K\) rate is
\begin{equation}
n_j^{\top}\big(v\,\hat t+\ell_j\,\omega\,\hat t^{\perp}\big)\ \ge\ -\alpha_c\,(h_j-0.04),\qquad \alpha_c=1.2\,\mathrm{s}^{-1}.
\label{eq:cbf}
\end{equation}
The implemented filter enforces the translational part of~\eqref{eq:cbf}, with the sign of \(v\) included so that reversing is treated like driving forward: the commanded speed is capped so that \(-v_{\mathrm{cmd}}\,n_j^{\top}\hat t\le\max\{0,\alpha_c(h_j-0.04)\}\) for every point. Only the approach component is capped, so riding parallel to a wall or through a gate that fits the deck is not slowed. The rotational term is handled separately: when the deck is within \(0.15\)\,m of an obstacle, a turn command that would lower its clearance is scaled toward zero as the clearance reaches \(0.04\)\,m. The combined condition~\eqref{eq:cbf} is therefore not enforced exactly, and even it would not establish physical safety without accounting for braking distance, the actuation delay of the lean, and tracking error. The filter caps the command; it is not a guarantee on the realized motion. If the projection onto the path advances less than \(0.1\)\,m in \(8\)\,s, the rider reverses at \(0.12\)\,m/s for \(2\)\,s and replans, at most three times per episode.

To adapt the rider to the layer, we also continue PPO on generated worlds: grid mazes built by randomized depth-first search, parks with trees, people, benches, and planter gates beside a polyline, and trails whose bends drift left and right like a walkway. A difficulty level narrows corridors from \(2.0\) to \(1.15\)\,m, moves props closer to the path, and grows maze size. The reward replaces the distance terms of~\eqref{eq:reward} with progress along the path, \(10\,\Delta s\), adds \(3\) per waypoint passed, and penalizes footprint clearance below \(0.1\)\,m and sustained contact with an obstacle, which also ends the episode.

\subsection{Navigation in held-out scenes}
\begin{figure*}[t]
\centering
\includegraphics[width=\textwidth]{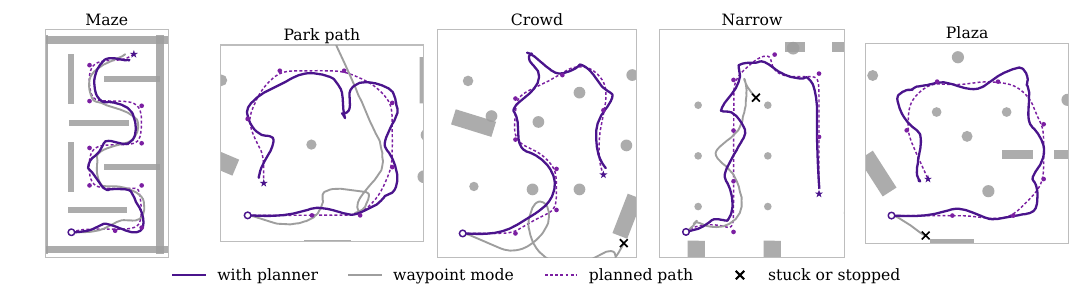}
\caption{Held-out scenes, top view, with obstacles as given to the planner. One episode per scene with the frozen forward rider, from the same start. With the navigation layer (dark) the rider finishes all five scenes. Driving straight at the waypoints (grey) it finishes the maze but stalls in every park, against a bench in \emph{Path} and \emph{Plaza} and against trees in \emph{Crowd} and \emph{Narrow}.}
\label{fig:scenes}
\end{figure*}

The held-out set is one maze and four park scenes (Fig.~\ref{fig:scenes}). The maze has corridors about \(1\)\,m wide, sharp corners, and ten waypoints. The parks have eight waypoints each among trees, benches, standing people, and planter gates, including a \(0.70\)\,m gate in \emph{Plaza} and two rows of trees \(2.2\)\,m apart in \emph{Narrow}. Each episode starts with a random heading offset of up to \(\pm0.4\)\,rad and has a fixed time limit of \(80\) to \(150\)\,s. Success requires every waypoint and the final ring hold, without a fall and without sustained obstacle contact. Each condition runs 20 episodes per scene (\navFFnavN\ in total) on seeds that were not used while the layer was developed. The \emph{waypoint mode} baseline is the setting the riders were trained in: the target is the next waypoint, with a disc-based barrier on park obstacles. We report failures as falls, collisions (sustained contact ended the episode), stuck (no progress in the last \(20\)\,s), or slow (still progressing at the limit).

\begin{table}[t]
\caption{Held-out navigation, 20 episodes on each of five scenes. Success with Wilson 95\% interval, mean fraction of waypoints reached, median finish time on successes, and failure counts.}
\label{tab:nav}
\centering
\setlength{\tabcolsep}{3.2pt}
\begin{tabular}{lcccccccc}
\toprule
 & \multicolumn{2}{c}{Success (\%)} & Wp. & Time & \multicolumn{4}{c}{Failures} \\
\cmidrule(lr){2-3}\cmidrule(lr){6-9}
Condition & rate & 95\% CI & (\%) & (s) & fall & coll. & stuck & slow \\
\midrule
\multicolumn{9}{l}{\emph{Forward stance}}\\
Waypoint mode & \navFFoldSucc & \navFFoldCI & \navFFoldArr & \navFFoldTime & \navFFoldFall & \navFFoldColl & \navFFoldStuck & \navFFoldSlow \\
Layer, frozen & \navFFnavSucc & \navFFnavCI & \navFFnavArr & \navFFnavTime & \navFFnavFall & \navFFnavColl & \navFFnavStuck & \navFFnavSlow \\
Layer, fine-tuned & \navFFtuneSucc & \navFFtuneCI & \navFFtuneArr & \navFFtuneTime & \navFFtuneFall & \navFFtuneColl & \navFFtuneStuck & \navFFtuneSlow \\
Layer, no filter & \navFFnocbfSucc & \navFFnocbfCI & \navFFnocbfArr & \navFFnocbfTime & \navFFnocbfFall & \navFFnocbfColl & \navFFnocbfStuck & \navFFnocbfSlow \\
Layer, zero residual & \navZeroSucc & \navZeroCI & \navZeroArr & \navZeroTime & \navZeroFall & \navZeroColl & \navZeroStuck & \navZeroSlow \\
\midrule
\multicolumn{9}{l}{\emph{Sideways stance}}\\
Waypoint mode & \navFSoldSucc & \navFSoldCI & \navFSoldArr & \navFSoldTime & \navFSoldFall & \navFSoldColl & \navFSoldStuck & \navFSoldSlow \\
Layer, frozen & \navFSnavSucc & \navFSnavCI & \navFSnavArr & \navFSnavTime & \navFSnavFall & \navFSnavColl & \navFSnavStuck & \navFSnavSlow \\
Layer, fine-tuned & \navFStuneSucc & \navFStuneCI & \navFStuneArr & \navFStuneTime & \navFStuneFall & \navFStuneColl & \navFStuneStuck & \navFStuneSlow \\
\bottomrule
\end{tabular}
\end{table}

\begin{figure*}[t]
\centering
\includegraphics[width=\textwidth]{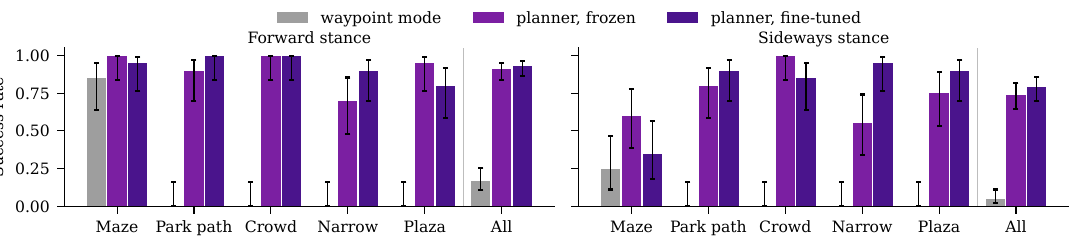}
\caption{Held-out success per scene, 20 episodes each, with Wilson 95\% intervals.}
\label{fig:navbench}
\end{figure*}

The layer turns a rider that stalls into one that finishes. Table~\ref{tab:nav} and Fig.~\ref{fig:navbench} give the results. In waypoint mode the forward rider finishes \navFFoldSucc\% of episodes. It handles the maze (\navFFoldMaze\%), whose waypoints sit on the corridor centerline, but fails in the parks, where the straight line between waypoints runs into a bench or a tree. Most failures are stuck episodes, not falls. With the layer and the same weights, success rises to \navFFnavSucc\%, and the rider reaches \navFFnavArr\% of waypoints on average. The sideways rider rises from \navFSoldSucc\% to \navFSnavSucc\%. Its weakest scene is the maze (\navFSnavMaze\%), where most failures are collisions at corners.

With the footprint filter removed, forward success is \navFFnocbfSucc\% with \navFFnocbfColl\ collision failures, against \navFFnavColl\ with the filter. With the planner and filter kept but the residual set to zero, the prior alone finishes \navZeroSucc\%. The learned residual is therefore what makes the planned path rideable. During development, three changes each removed a failure mode we observed: a profile floor that keeps the rider above the speed it can track, a lag-shifted profile lookup that brakes before corners rather than in them, and smoothing of the whole path rather than of each segment, so the path has no kinks at the waypoints.

\begin{figure}[t]
\centering
\includegraphics[width=\columnwidth]{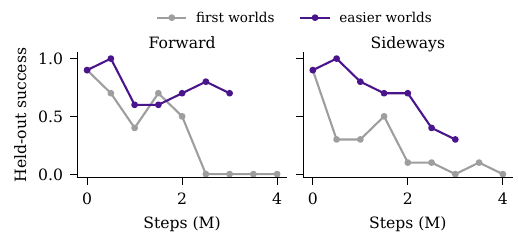}
\caption{Held-out success (10 episodes per point) while fine-tuning on generated worlds. On the first worlds the rider forgets how to finish the held-out scenes. On easier worlds it peaks after \(5\times10^5\) steps.}
\label{fig:finetune}
\end{figure}

Fine-tuning shows forgetting directly, which is the failure the retention filter is designed to stop. Fig.~\ref{fig:finetune} tracks held-out success while PPO continues on generated worlds, evaluated on 10 held-out episodes every \(5\times10^5\) steps. On the first generated worlds the rider started with a random heading and the difficulty ramped quickly. Held-out success then fell from \(0.9\) to \(0\) for both riders within \(4\times10^6\) steps, and most late failures were sustained wall contact; no acceptance test was applied, so nothing kept the earlier policy. We then made the worlds easier. The rider started within \(0.3\)\,rad of the first path direction, mazes started with \(2\)\,m corridors, the world mix was \(30\%\) mazes, \(50\%\) gently bending trails, and \(20\%\) parks, the difficulty ramped more slowly, and the learning rate was \(3\times10^{-5}\) with a KL limit of \(0.01\) and half the exploration noise. Held-out success then peaked at \(1.0\) after \(5\times10^5\) steps for both stances before declining more slowly. On the 20-episode benchmark, the fine-tuned forward rider finishes \navFFtuneSucc\% with a median time of \navFFtuneTime\,s against \navFFnavTime\,s frozen. The fine-tuned sideways rider finishes \navFStuneSucc\%, with gains in the parks and a loss in the maze (\navFStuneMaze\% against \navFSnavMaze\%). The success differences lie within the intervals; the time saving does not. The fine-tuned checkpoint was chosen on held-out scenes with seeds disjoint from the benchmark, so its scenes, though not its episodes, informed the choice.

\subsection{Earned posture authority}
The target pose shown in tier~4 (Fig.~\ref{fig:story}) is the posture of an experienced rider: a deep crouch with the knees well bent, the chest low over the deck, and the arms out. We build \(q_{\mathrm{pro}}\) for the sideways stance by damped least squares on the settled crouch, with both soles held on the pads: the subtree center of mass is lowered by \(0.15\)\,m over the same point on the axle, the chest is pitched \(0.12\)\,rad toward the deck, and the arms are set out (shoulder roll \(\pm0.85\)\,rad, elbows bent about \(0.6\)--\(0.7\)\,rad). The knees go from about \(0.57\)\,rad to \(1.45\) (front) and \(1.33\)\,rad (rear), the hip flexion from about \(0.35\) to \(1.3\)--\(1.5\)\,rad, and the center of mass drops by \(0.147\)\,m. The largest sole error of the solved pose is \(8.4\)\,mm. In the pose term, \(w_q=0.01\), \(\varsigma^2=0.3\), and \(W\) weights the legs by \(1\), the waist by \(0.3\)--\(0.8\), the arms by \(0.4\), and the wrists by \(0\); the term is at most \(0.01\) per policy step, below the fall penalty and the finish bonus over a \(60\)\,s polygon. All posture runs use polygon missions, start from the trained sideways polygon rider, and train with learning rate \(5\times10^{-5}\), a KL limit of \(0.015\), and \(0.7\) times the loaded exploration noise in four environments.

The first attempt raised the level by \(\Delta b=0.1\) after each window of 10 training episodes with success at least \(0.5\) and falls at most \(0.3\), with no back-off, and a floor forced the level to reach \(b=1\) at \(80\%\) of training. The second attempt removes the floor and uses \(\Delta b=0.05\), a window of 12 episodes, \(\sigma_{\uparrow}=0.6\), \(\phi_{\uparrow}=0.2\), \(\sigma_{\downarrow}=0.2\), \(\phi_{\downarrow}=0.5\), and \(\rho_b=0.3\); the four environments share their upper-median level. A wheel speed above \(2\)\,m/s after the first second counts as a fall, and the potential \(\hat s\) is capped at \(3\)\,m. The kept checkpoint is the one at the highest level that passes both at that level (\(\ge7/10\) successes, \(\le1/10\) falls) and at the basic crouch (\(\ge4/6\) successes, \(\le1/6\) falls).

\begin{table}[t]
\caption{Polygon success and falls against posture level \(b\) (sideways stance, noise-free). Frozen: the trained polygon rider without posture training, 4 episodes per level. Attempts~1 and~2: their kept checkpoints, 10 episodes per level. A dash means not measured.}
\label{tab:style}
\centering
\setlength{\tabcolsep}{4pt}
\begin{tabular}{ccccccc}
\toprule
 & \multicolumn{2}{c}{Frozen (of 4)} & \multicolumn{2}{c}{Attempt 1 (of 10)} & \multicolumn{2}{c}{Attempt 2 (of 10)} \\
\cmidrule(lr){2-3}\cmidrule(lr){4-5}\cmidrule(lr){6-7}
Level \(b\) & success & falls & success & falls & success & falls \\
\midrule
0    & 4 & 0 & 8 & 2 & 7 & 0 \\
0.1  & 2 & 1 & -- & -- & -- & -- \\
0.2  & 1 & 0 & -- & -- & -- & -- \\
0.25 & -- & -- & 7 & 0 & 9 & 0 \\
0.3  & 1 & 0 & -- & -- & -- & -- \\
0.5  & 0 & 3 & 0 & 7 & 0 & 10 \\
0.75 & -- & -- & 0 & 10 & 0 & 10 \\
1.0  & 0 & 4 & 0 & 10 & 0 & 10 \\
\bottomrule
\end{tabular}
\end{table}

The rider cannot simply be handed the pro posture. Without posture training, the polygon rider loses most of its successes by \(b=0.1\)--\(0.3\) and falls in most episodes from \(b=0.5\) (Table~\ref{tab:style}, four episodes per level, so these are coarse).

A forced schedule failed. The first attempt ran for \(4\times10^6\) steps. At full depth (\(b=1\)) its checkpoints succeeded on \(0\) of \(10\) episodes at every evaluation, every \(2.5\times10^5\) steps, with every episode a fall. Training success fell from \(0.75\) in the first rollouts to \(0.39\) by \(2.2\times10^5\) steps, about \(0.1\)--\(0.2\) from \(4\times10^5\) to \(1.4\times10^6\), and \(0\) from \(1.8\times10^6\), where nearly every training episode ended in a fall. From about \(2\times10^5\) steps on, training success stayed below the window threshold of \(0.5\), so from then on the level could rise only through the floor, which outran the rider. A forced schedule is exactly an update that is kept without an acceptance test. A second cause showed in the returns, which fell to between \(-1000\) and \(-3600\) per episode, far below what the fall penalty explains. In three episodes of the final checkpoint at \(b=0.5\), the wheel ran away to \(30\)\,m/s before the fall check fired. The potential \(\hat s\) then predicted a stopping point several kilometres away and cost about \(-360\) per episode, against \(-30\) for the fall. The kept checkpoint of this attempt did learn something: at \(b=0.25\) it finishes \(7\) of \(10\) polygons with no falls, where the frozen rider finished \(1\) of \(4\) at \(b=0.2\) and \(0.3\). It also lost some of the fundamentals, with \(2\) falls in \(10\) at the basic crouch.

The second attempt ran for \(6\times10^6\) steps. Two further changes were tried and left out: starting each episode already in the crouch of the current level, and recomputing the stance controller's center-of-mass reference, lean synergy, and hub gains at each level, both made the frozen rider fall more at \(b=0.1\)--\(0.2\) (four episodes per level).

\begin{figure}[t]
\centering
\includegraphics[width=\columnwidth]{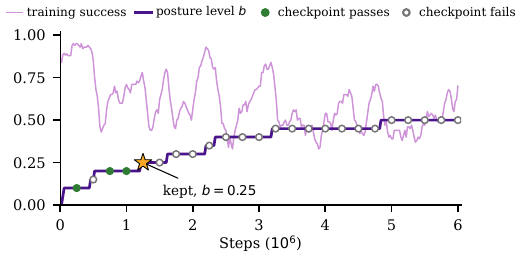}\\[3pt]
\includegraphics[width=\columnwidth]{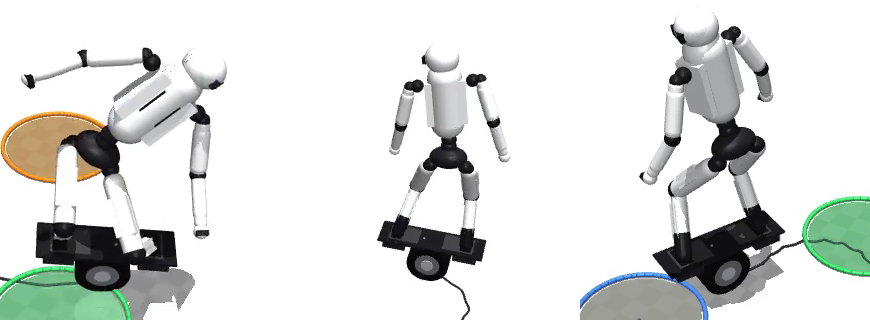}
\caption{Attempt~2 of earned posture authority (sideways stance, one seed). Top: posture level and training success; dots are checkpoints, filled if they pass both the level test and the basic-crouch test; the star is the kept checkpoint. Bottom: the frozen rider at \(b=1\) about to fall, the kept checkpoint riding at \(b=0.25\), and the final checkpoint at \(b=0.5\).}
\label{fig:posture}
\end{figure}

The earned schedule climbed more slowly and did not destroy the riding skill (Fig.~\ref{fig:posture}). The level reached \(b=0.1\) after \(6\times10^4\) steps, \(0.25\) after \(1.2\times10^6\), \(0.4\) after \(2.3\times10^6\), and \(0.5\) after \(4.8\times10^6\), and stayed at \(0.5\) to the end; there, training success was \(0.37\)--\(0.70\) and training falls \(0.15\)--\(0.43\) per rollout. Of the 24 checkpoints, four passed both tests, all at \(b\le0.25\). The kept one, at \(1.25\times10^6\) steps and \(b=0.25\), finished 9 of 10 polygons at its level with no fall, and 5 of 6 at the basic crouch with no fall. The test did its job at \(b=0.3\): the checkpoint at \(2\times10^6\) steps finished 9 of 10 at its level but only 3 of 6 at the basic crouch, with one fall, and was rejected. Evaluated across levels (Table~\ref{tab:style}), the kept checkpoint finishes 7 of 10 at \(b=0\) and 9 of 10 at \(b=0.25\), with no fall at either, where attempt~1 fell twice at \(b=0\); from \(b=0.5\) it falls in every episode. These are the selection episodes, so they are not a held-out test. The earned schedule therefore keeps the fundamentals and a quarter of the pro crouch, but no checkpoint at half the crouch passes. A run with the same schedule in the forward stance, with its target pose built the same way, kept a checkpoint only at \(b=0.05\).

\subsection{Future work: the full ladder}
The full method is specified so that each part can fail. We plan, with at least five training seeds per stance and the test budget of Proposition~\ref{prop:retain} fixed in advance:
\begin{itemize}
\item \emph{Retention:} the acceptance filter against replay alone and against no protection, measured by the certified bounds on earlier skills during each stage, and the fraction of rounds rejected.
\item \emph{Ladder components:} remove, one at a time, earned authority, scaffold fading, the coach, replay, and the certified gate, against the staged baseline.
\item \emph{Capacity:} depth sweeps and identity growth against a network trained at the final depth, width against depth at matched parameters, and PPO against a contrastive critic.
\item \emph{Skills:} chained skills, slalom with friction shifts, and the tier-4 skills of Fig.~\ref{fig:story}.
\end{itemize}

\subsection{Limitations}
All results come from one simulator and one training seed per stance, with no hardware experiment and no sweep of mass, delay, sensor noise, or pushes; the stopping model, yaw rates, and profile constants were identified in the same simulator, and the soles are welded. The reported runs use point estimates, not the acceptance filter or certified gate, so Propositions~\ref{prop:retain} and~\ref{prop:gate} describe the method rather than these runs, and they cover kept, noise-free policies only. The schedules in Fig.~\ref{fig:story} are untuned, and the stance comparison confounds posture with the sideways gains. The navigation layer was designed while watching a few held-out scenes, its filter does not certify the realized motion, and park pedestrians stand still. The posture phase is preliminary: one seed, sideways stance, polygon missions, selection-episode evaluation, and no level above \(b=0.25\) passed. The ankle wrench of Fig.~\ref{fig:ride} is a probe only and is not part of any trained policy.

\section{Conclusion}
A rider's manual says what to achieve, what never to do, and which way each action pushes, but not how much or when. Written as goal and failure predicates, a safe set, sign constraints, and a tier order, it defines a sequence of constrained learning problems in which each new skill must be learned without losing the earlier ones. Earned-Authority Apprenticeship addresses that sequence with a prior that satisfies the sign rules, a shield on the lean, identity-initialized growth that starts each tier feasible, and an acceptance filter whose kept checkpoints provably keep every earlier certificate with high probability in simulation. In its fixed special case, a residual policy over the prior turns and stops where the prior alone does not, and the same rider, unchanged, goes from turns to mazes and parks once a navigation layer accounts for the plant. Fine-tuning without protection forgot the held-out skill, and a posture schedule forced without a test destroyed the riding skill; both are the failures the acceptance filter is meant to prevent. The last rung, riding like a pro, has begun: with an earned schedule and a test that keeps the basic crouch, the rider holds a quarter of the target crouch and finishes 9 of 10 polygons there without a fall, but no checkpoint at half the crouch passed; climbing the rest is open. Running the filter and the certified gate, with seeds and a hardware rider, is the next step.

\bibliographystyle{IEEEtran}
\bibliography{refs}
\end{document}